\def\TopoDexAuthorVersion{1}\def\TopoDexCombined{1}
\ifdefined\pdfminorversion\pdfminorversion=7\fi
\documentclass[10pt,twocolumn,letterpaper]{article}
\usepackage[pagenumbers]{cvpr}
\usepackage{xcolor}

\usepackage{stfloats}

\usepackage{amsmath,amsfonts,bm}

\def\eqref#1{equation~\ref{#1}}

\def\1{\bm{1}}

\DeclareMathAlphabet{\mathsfit}{\encodingdefault}{\sfdefault}{m}{sl}
\SetMathAlphabet{\mathsfit}{bold}{\encodingdefault}{\sfdefault}{bx}{n}

\ifdefined\TopoDexSupplementOnly
\else
\usepackage{microtype}
\fi
\usepackage{colortbl}
\ifdefined\TopoDexSupplementOnly
\else
\fi
\definecolor{topoblue}{HTML}{3F78B5}
\definecolor{topopurple}{HTML}{9875BE}
\definecolor{topogreen}{HTML}{78AD8A}
\definecolor{revYellow}{HTML}{C58A00}
\newcommand{\resultblank}{\textemdash}
\definecolor{cvprblue}{rgb}{0.21,0.49,0.74}
\usepackage[pagebackref,breaklinks,colorlinks,allcolors=cvprblue]{hyperref}

\DeclareRobustCommand{\revP}[2]{#2}

\ifdefined\TopoDexSupplementOnly
\else
\renewcommand{\paragraph}[1]{\vspace{.5em}\noindent\textbf{#1.}}
\fi

\DeclareRobustCommand{\revAuthor}[1]{\textcolor{red}{#1}}
\DeclareRobustCommand{\revData}[1]{\textcolor{blue}{#1}}
\DeclareRobustCommand{\revYellow}[1]{\textcolor{revYellow}{#1}}
\DeclareRobustCommand{\revBlue}[1]{\textcolor{blue}{#1}}
\definecolor{revisiongreen}{RGB}{0,128,0}
\DeclareRobustCommand{\revGreen}[1]{\textcolor{revisiongreen}{#1}}
\definecolor{revisionpurple}{RGB}{128,0,128}
\DeclareRobustCommand{\revPurple}[1]{\textcolor{revisionpurple}{#1}}

\renewcommand{\revAuthor}[1]{#1}
\renewcommand{\revData}[1]{#1}
\renewcommand{\revYellow}[1]{#1}
\renewcommand{\revBlue}[1]{#1}
\renewcommand{\revGreen}[1]{#1}
\renewcommand{\revPurple}[1]{#1}

\DeclareRobustCommand{\revReview}[1]{\textcolor{black}{#1}}

\DeclareRobustCommand{\revPP}[1]{\textcolor{black}{#1}}

\def\confName{CVPR}
\def\confYear{2027}

\title{TopoDex: Topology-Structured Action Generation for Dexterous Vision-Language-Action Models}
\hypersetup{pdftitle={TopoDex: Topology-Structured Action Generation for Dexterous Vision-Language-Action Models}}

\ifdefined\TopoDexAuthorVersion
\hypersetup{pdfauthor={Mengzhe Wang, Jiayi Li, Yibo Bai, Rui Zhang, Yuhong Zhang, Chang Su, Yufei Liu, Junnan Nie, Shibo Jin, Haoqian Wang, Yihang Li}}
\author{Mengzhe Wang$^{1,2,3,*}$\quad Jiayi Li$^{2,*}$\quad Yibo Bai$^{2}$\quad Rui Zhang$^{1,3}$\quad Yuhong Zhang$^{1,3}$\\[2pt]
Chang Su$^{3}$\quad Yufei Liu$^{3}$\quad Junnan Nie$^{4}$\quad Shibo Jin$^{2}$\quad Haoqian Wang$^{1,\dagger}$\quad Yihang Li$^{2,\dagger}$\\[4pt]
$^{1}$Tsinghua University\qquad $^{2}$JD Explore Academy\qquad $^{3}$TsingTec\qquad $^{4}$Peking University\\[2pt]
\small $^{*}$Equal contribution\qquad $^{\dagger}$Corresponding authors}

\else
\author{Anonymous Authors}
\fi

\ifdefined\TopoDexCombined
\else
  \ifdefined\TopoDexSupplementOnly
    \input{crossrefs/paper-labels}
  \else
    \input{crossrefs/appendix-labels}
  \fi
\fi
\begin{document}
\ifdefined\TopoDexSupplementOnly
\else


\twocolumn[{
\renewcommand\twocolumn[1][]{#1}
\maketitle
\begin{minipage}{\textwidth}
\centering
\includegraphics[width=\textwidth]{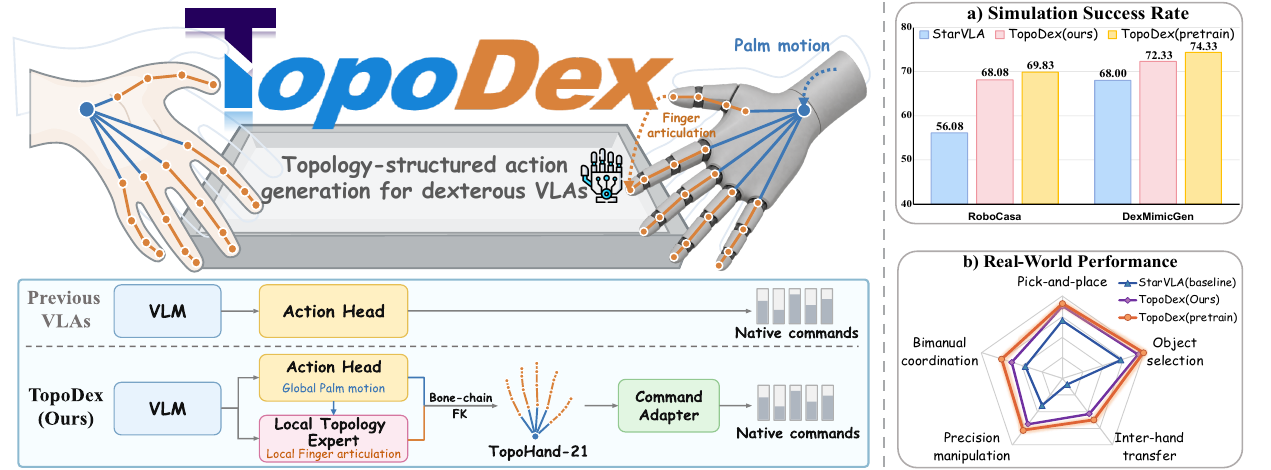}
\captionsetup{hypcap=false}


\captionof{figure}{\textbf{TopoDex: improving dexterous manipulation with hand topology.} Shared hand geometry, VLA integration, and simulation and real-world results. TopoDex improves robot-only performance, with further gains from human pretraining.}
\label{fig:teaser}
\end{minipage}
\par\vspace{6pt} 
}]


\setcounter{dbltopnumber}{1}
\begingroup
\begin{abstract}


Vision--language--action (VLA) models for dexterous manipulation must translate visual and linguistic intent into coordinated palm and {multi-finger} motion. \revReview{However, many dexterous VLAs predict robot-native action vectors without explicitly incorporating hand topology. Differences between human and robot action interfaces further complicate the reuse of human motion supervision.} We present TopoDex, a topology-structured action framework for dexterous-hand VLAs. TopoDex uses TopoHand-21 as a shared geometric interface for human and robot hands. {\revReview{The Global Expert predicts palm trajectories, while the Local Topology Expert conditions finger articulation on these trajectories using skeletal connectivity, temporal context, and finger interactions.}} \revReview{Bone-chain forward kinematics reconstructs desired hand trajectories from both motions and observed hand morphology.} An embodiment-specific {Command Adapter} maps the reconstructed trajectories and execution state to \revAuthor{native commands}. TopoDex adopts a \revAuthor{modular design} that supports different VLA backbones and action heads, with shared human pretraining and robot {post-training}.
With robot-only training, TopoDex reaches 68.08\% and 72.33\% success rates on RoboCasa and DexMimicGen, improving over StarVLA by \revPP{12.00 and 4.33 percentage points (pp)}, respectively.
{TopoDex averages a 69.5\% category-macro success rate across three robot platforms}, improving over StarVLA by \revPP{10.7~pp}.
Human pretraining further improves performance in both simulation and real-world experiments. \revAuthor{\revReview{These results support hand topology as a reusable structural prior for dexterous VLA action generation across the evaluated robot embodiments.}}
\end{abstract}

\endgroup
\section{Introduction}
\label{sec:introduction}

{Vision--language--action (VLA) models combine visual perception, language understanding, and action prediction to learn multi-finger dexterous manipulation policies \citep{DBLP:journals/corr/abs-2511-17366,DBLP:journals/corr/abs-2507-12440,DBLP:conf/cvpr/ZhangXZMHBPYLYLTSZDGZZX26,DBLP:journals/corr/abs-2602-16710}. To grasp, move objects, and use tools, the policy must coordinate spatial hand transport with finger configuration. {Existing methods typically predict palm poses and finger commands through action heads, learning palm--finger dependencies from demonstrations.}}

However, unstructured action generation does not fully exploit the hand's
intrinsic kinematics. Specifically, palm motion changes every digit's global pose, whereas local
rotations propagate along bone chains to affect downstream segments. These kinematic relationships constrain fingertip trajectories
and grasp configurations, providing a structural basis for
coordinated palm--finger motion.

We introduce \textbf{TopoDex}, a topology-structured action-generation framework that attaches to existing VLAs and explicitly incorporates hand kinematics into conditioning and trajectory generation. Using \textbf{TopoHand-21} as a shared geometric  interface, TopoDex
factorizes motion into global palm transport and local bone-chain
articulation while retaining hand-specific morphology. {As Figure~\ref{fig:teaser} illustrates, TopoDex generates coordinated hand motion in shared geometry before mapping it to robot-native controls.}

TopoDex adopts a \revAuthor{modular design} that retains the global action head's generation mechanism while adding topology conditioning and local structured generation. {\revAuthor{The \textbf{Local Topology Expert} encodes observed hand geometry along skeletal connections and incorporates recent motion history.} \revAuthor{It then generates local articulation conditioned on predicted palm trajectories.}} \revAuthor{With given bone lengths, \revYellow{forward kinematics (FK)} propagates
rotations along each chain and combines them with palm motion to
reconstruct complete hand trajectories.} An
embodiment-specific \textbf{Command Adapter} combines desired geometry
with execution state to produce robot controls.

Topology supplies a kinematic structural prior, while human demonstrations provide experience of palm--finger coordination across tasks. To exploit this experience, we pretrain TopoDex-equipped VLAs on egocentric human manipulation data from EgoDex \citep{DBLP:conf/iclr/HoqueHYSZ26}. Its interaction scenes and continuous hand motion supervise coordinated actions under visual--language conditions.

TopoDex translates structured motion into manipulation gains across embodiments. With robot-data training,
SR rises by \revPP{12.00~pp} on RoboCasa and \revPP{4.33~pp} on DexMimicGen.
{Category-macro} SR increases by \revPP{10.2~pp}, \revPP{10.0~pp}, and \revPP{12.0~pp} on BrainCo Revo~2,
Dex3, and Wuji Hand~2 across five manipulation categories.
 {Using the same Qwen backbone,
TopoDex improves GR00T flow matching and OFT regression by \revPP{12.00~pp} and
\revPP{15.25~pp}, respectively, \revBlue{on RoboCasa}.}
Human pretraining adds \revPP{1.75~pp} and \revPP{2.00~pp} on the two simulation benchmarks
{and \revGreen{\revPP{2.8~pp}} averaged across the three {robot} platforms.}
Our core contributions are:
\begin{itemize}
\item \textbf{Topology-structured action generation.}
{We propose a hand-topology-guided action-generation
framework that explicitly models palm--finger coupling and
kinematic-chain constraints through palm-trajectory-conditioned
finger articulation and \revYellow{bone-chain FK}.}
\item \textbf{Shared geometric actions and embodiment-specific execution.}
\revBlue{\revReview{TopoHand-21 provides shared geometric supervision across human pretraining and robot post-training. Embodiment-specific Command Adapters map predicted trajectories to native controls.}}
\item \textbf{Multi-embodiment simulation and {real-world} evaluation.}
Experiments on hands with different kinematic structures and degrees of
freedom assess manipulation performance and applicability across
embodiments.
\end{itemize}

\begin{figure*}[!b]
\centering
\includegraphics[width=\textwidth,trim=0 1.5bp 0 1.5bp,clip]{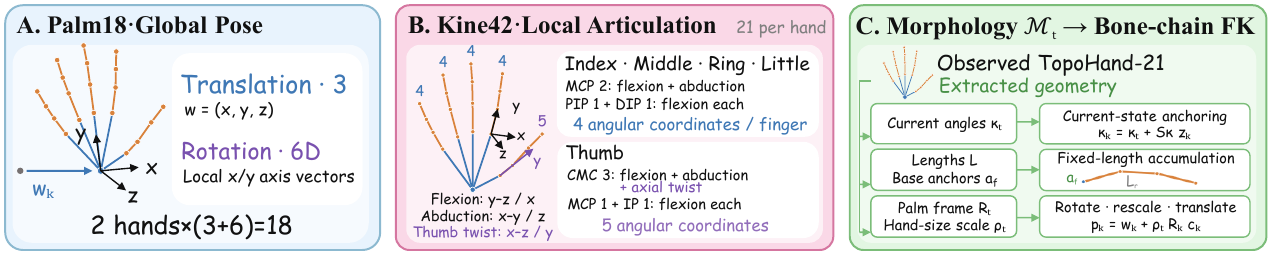}
\caption{\textbf{Factorized hand action representation.}
Palm18 models global placement and Kine42 models local articulation.
Observed morphology anchors bone-chain FK to reconstruct TopoHand-21.}
\label{fig:action_representation}
\label{fig:supp_action_representation}
\end{figure*}

\section{\revBlue{Related work}}
\label{sec:related_work}

\subsection{\revBlue{Dexterous vision--language--action models}}

Vision--language--action (VLA) policies connect vision and language to robot control, using large-scale pretraining and diverse robot data to improve generalization {\citep{DBLP:journals/corr/abs-2410-24164,DBLP:conf/rss/BrohanBCCDFGHHH23,DBLP:conf/corl/KimPKXB0RFSVKBT24,DBLP:conf/rss/GhoshWPBMDHK0LT24,DBLP:conf/corl/ZitkovichYXXXXW23}}. Dexterous VLAs must additionally coordinate wrist transport with articulated fingers. Existing approaches expose this interface through wrist/hand retargeting, shared motion codebooks, or staged end-effector--grasp planning followed by finger generation {\citep{DBLP:journals/corr/abs-2606-12109,DBLP:journals/corr/abs-2507-12440,DBLP:conf/iclr/ZhangLSW26}}. {At the architectural level, modular VLAs separate perception backbones and global heads for independent replacement \citep{DBLP:journals/corr/abs-2604-05014}.} {TopoDex introduces {palm-conditioned bone-chain generation} into modular VLAs, coordinating palm transport and finger articulation across different backbones and action heads.}

\subsection{\revBlue{{Hand geometry and structural priors}}}

Prior work represents hand geometry through parametric anatomy and image-based reconstruction, or generates hand--object interaction trajectories that can later be retargeted to robots {\citep{DBLP:conf/cvpr/PavlakosSRKFM24,DBLP:journals/tog/0002TB17,DBLP:journals/corr/abs-2602-13444}}. Other methods use wrist/fingertip interfaces or hand--object keypoint graphs to preserve correspondences during transfer \citep{DBLP:journals/corr/abs-2606-10614,DBLP:journals/corr/abs-2606-16272}. {Hand structure thus provides correspondences for motion transfer and can also guide computation and motion generation.} \revAuthor{\revReview{PhysGraph explores structural attention and per-link tokens~\citep{DBLP:journals/corr/abs-2603-01436}, DexGrasp-Zero cross-morphology graph alignment~\citep{DBLP:journals/corr/abs-2603-16806}, DigitCode symbolic bone and finger units~\citep{DBLP:journals/corr/abs-2608-03127}, and WristMimic kinematic or contact-guided wrist--finger control~\citep{DBLP:conf/eccv/YuKC26}.}} {TopoDex incorporates hand topology into both observation encoding and future articulation generation, making skeletal structure part of the VLA action-generation process.}

\subsection{\revBlue{Human data and cross-embodiment learning}}

Egocentric datasets provide diverse hand--object motion for pretraining and transfer {\citep{DBLP:conf/cvpr/GraumanWBCFGH0L22,DBLP:conf/iccv/KwonTSBP21,DBLP:conf/cvpr/LiuLJLWSLFWY22,lin2026egowild2dex}}. {EgoMimic, EgoDex, H-RDT, METIS, and EgoScale investigate human--robot co-training, egocentric 3D hand supervision, and staged human-to-robot initialization {\citep{DBLP:conf/aaai/BiWLTSSZ26,DBLP:journals/corr/abs-2511-17366,DBLP:conf/iclr/HoqueHYSZ26,DBLP:conf/icra/KareerPPMCWHX25,DBLP:journals/corr/abs-2602-16710}}. Being-H0 and Being-H0.7 explore motion tokenization and latent world-action modeling \citep{DBLP:journals/corr/abs-2507-15597,DBLP:journals/corr/abs-2605-00078}.} Predictive alternatives forecast states~\citep{yang2026rise} or interaction trajectories, or retrieve egocentric data for post-training~{\citep{DBLP:conf/eccv/GoswamiBFYZKRKL26,DBLP:journals/corr/abs-2609-05892,DBLP:journals/corr/abs-2608-04196,DBLP:conf/rss/WenLS0D0A24}}.

\revPurple{Using these data across embodiments is challenging because action spaces differ~\citep{DBLP:journals/corr/abs-2408-11812}. Prior work explores shared state or action representations~\citep{DBLP:journals/corr/abs-2606-10683,DBLP:conf/iclr/LiuWLTCWX0025,DBLP:conf/icra/MuYBJBLXP26,DBLP:conf/cvpr/ZhengLLZWO0LZZ25}, morphology modeling with URDF, and state--action analysis~\citep{DBLP:journals/corr/abs-2602-16712,DBLP:journals/corr/abs-2609-02546}. XL-VLA maps shared latents to native commands through hand-specific decoders, while GALA learns geometry-aware latent actions~\citep{DBLP:conf/cvpr/JiangLYHJDAWZ26,DBLP:journals/corr/abs-2609-21948}. AdvDex, UniDex, and UHAS establish correspondence through human--robot joints, actuator functions, and canonical geometric deformations, respectively~\citep{DBLP:journals/corr/abs-2607-03570,DBLP:conf/cvpr/ZhangXZMHBPYLYLTSZDGZZX26,DBLP:journals/corr/abs-2608-14028}. TopoDex uses TopoHand-21 for shared geometric supervision and skeletal topology for structured motion generation before native command adaptation.}

\section{Method}
\label{sec:method}

{TopoDex integrates topology-structured action generation into existing VLA models.} {\revAuthor{We factor hand motion into global palm transport and local finger articulation.} \revAuthor{Predicted palm trajectories condition local articulation, and bone-chain FK reconstructs the complete hand trajectory.}} \revBlue{An embodiment-specific adapter maps shared geometry to native commands:}
\begin{equation}
\begin{aligned}
\mathbf P&=\operatorname{FK}_{\rm chain}
(\mathbf G,\boldsymbol\kappa;\mathcal M_t),\\
\mathbf U&=\revYellow{g}(\mathbf P,\mathcal E_t).
\end{aligned}
\label{eq:method_workflow}
\end{equation}
Here $\mathbf G$, $\boldsymbol\kappa$, and $\mathcal M_t$ denote future palm trajectories, local bone-chain angles, and observed morphology. Chain FK yields TopoHand-21 $\mathbf P$ (Desired); $\revYellow{g}$ uses execution context $\mathcal E_t$ to map it to \revYellow{native commands} $\mathbf U$ (Command).

\begin{figure*}[!t]
\centering
\includegraphics[width=\textwidth,trim=0 1.5bp 0 1.5bp,clip]{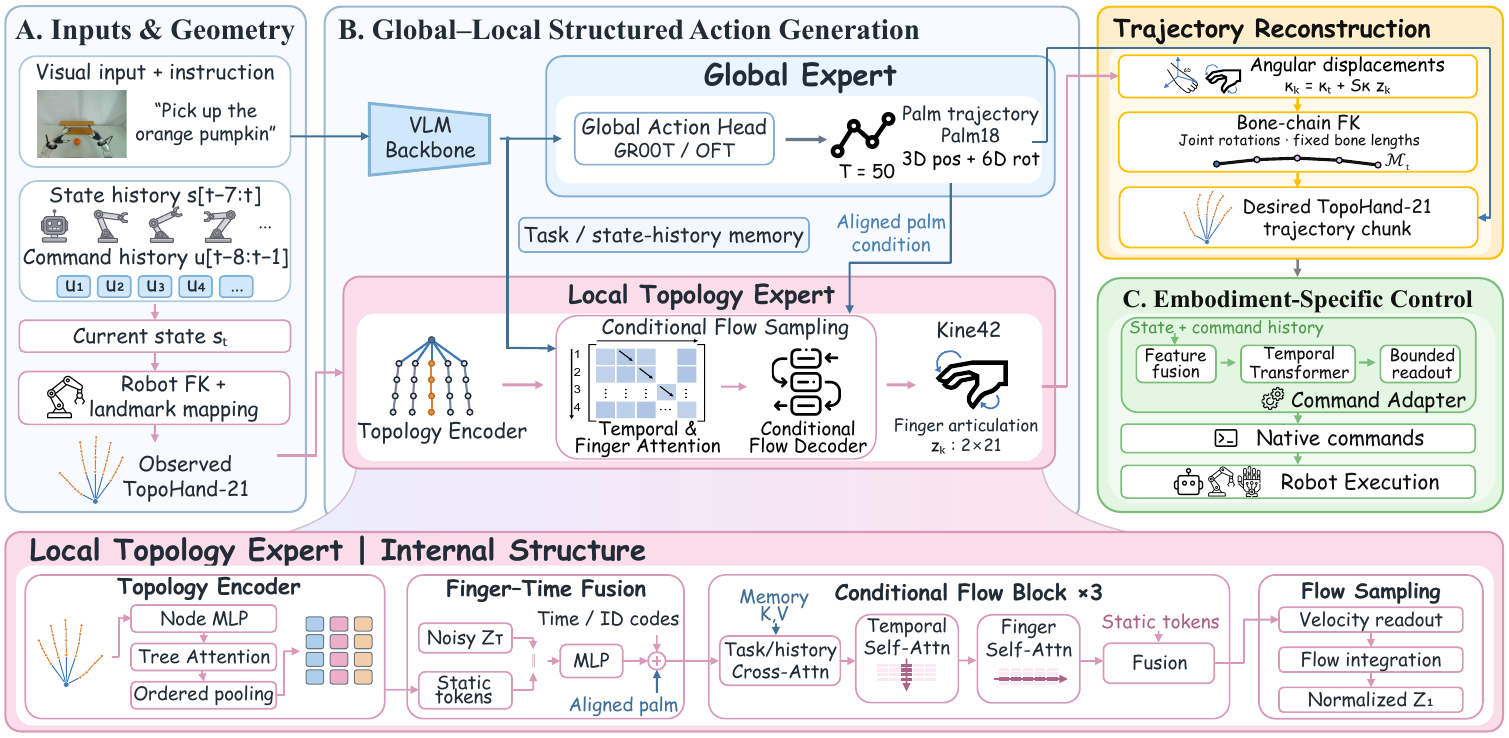}
\captionsetup{hypcap=false}
\caption{\textbf{Global--local action generation.} Global palm motion and local
articulation are composed through bone-chain FK with observed morphology,
producing Desired geometry for native adaptation.}
\label{fig:tact_architecture}
\end{figure*}

\subsection{\revBlue{Shared hand kinematic representation}}
\label{sec:method_problem}
\label{sec:unihand21}
\label{sec:architecture_overview}
\label{sec:hand_representation}

\revReview{Dexterous hands differ in control interfaces.} \revReview{TopoHand-21 defines a shared geometric interface with one wrist and five semantic four-node finger chains}, ordered MCP--PIP--DIP--\revYellow{Tip} for non-thumb fingers and CMC--MCP--IP--\revYellow{Tip} for the thumb. These roles follow MANO and standard hand skeletons~{\citep{DBLP:conf/cvpr/PavlakosSRKFM24,DBLP:journals/tog/0002TB17}}. {Native FK and semantic sampling map measured state $\mathbf s_t$ to current geometry $\mathbf P_t\in\mathbb R^{2\times21\times3}$, \revReview{indexing hands, landmarks, and coordinates.}}

\revReview{Figure~\ref{fig:action_representation}A depicts Palm18. At future step $k$, each hand is encoded by a 3D wrist position $\mathbf w_k$ and a 6D rotation representation~\citep{DBLP:conf/cvpr/ZhouBLYL19}, with the hand index omitted. Concatenating both hands gives $\mathbf G_k\in\mathbb R^{18}$.} The two palm-axis vectors are orthogonalized into $\mathbf R_k\in SO(3)$.

{Figure~\ref{fig:action_representation}B depicts Kine42. \revReview{Non-thumb digits use four angular coordinates:} base flexion, abduction, and two downstream flexions. \revReview{The thumb adds a fifth angle for bending-plane twist.}} \revReview{This representation uses $4\times4+5=21$ angular coordinates per hand}, giving bimanual $\boldsymbol\kappa\in\mathbb R^{42}$.

Figure~\ref{fig:action_representation}C shows how observed morphology anchors reconstruction. Current landmarks provide fitted angles $\boldsymbol\kappa_t$ and morphology $\mathcal M_t$, comprising digit-base anchors, bone lengths, reference axes, and scale. {With $\mathcal M_t$ fixed within each chunk, reconstruction applies angular displacements relative to $\boldsymbol\kappa_t$, preserving hand size and chain geometry.} {Shared semantics provide correspondence across hands, while observed morphology specifies the geometry used to realize the predicted motion.}

\subsection{\revBlue{Topology-structured action generation}}
\label{sec:palm2finger_generation}

\revPurple{The local branch encodes current geometry and motion history. Conditioned on task context and palm predictions, it generates angular displacements through conditional flow matching with temporal and inter-finger attention. Bone-chain FK reconstructs TopoHand-21 Desired trajectories from these angles, palm poses, and observed morphology.}

\subsubsection{\revBlue{Topology and motion-context encoding}}
\label{sec:topology_encoder}

\noindent\revAuthor{\textbf{Topology Encoder.}} \revPurple{Figure~\ref{fig:tact_architecture}B shows how node embeddings, tree attention, and ordered pooling encode bone-chain connectivity and anatomical node roles for local generation. We express landmarks relative to the palm to remove global translation and rotation, then divide by the mean wrist-to-base distance $\rho_t$ to normalize hand size. Each node descriptor $\mathbf x_j$ combines normalized position, a parent-relative bone vector, normalized bone length, and $\log\rho_t$. The geometric features describe hand shape, while $\log\rho_t$ preserves physical size. We encode and aggregate nodes as follows:}
\begin{equation}
\begin{aligned}
\widetilde{\mathbf h}_j&=\operatorname{TreeAttn}
\bigl(\operatorname{MLP}(\mathbf x_j)+\mathbf e_j,\,
\mathbf H_{\mathcal N(j)}\bigr),\\
\mathbf F_f&=\operatorname{Pool}_{\rm ordered}
(\widetilde{\mathbf h}_{f,1:4}).
\end{aligned}
\label{eq:tree_encoding}
\end{equation}
Here $\mathbf e_j$ encodes hand side, finger, depth, and node identity; $\mathbf H_{\mathcal N(j)}$ contains similarly embedded self, parent, and child features. \revAuthor{Learned biases encode parent-to-child and child-to-parent directions.} Ordered pooling concatenates and projects four chain nodes into $\mathbf F_f$, preserving joint roles. \revAuthor{Wrist and finger-base features form a palm token. Palm and finger tokens form static topology features $\mathcal T_t$.}

\noindent\revAuthor{\textbf{History Encoder and Task Resampler.}} Recent motion distinguishes approach, grasp, and release beyond current shape. \revReview{A separate {History Encoder} encodes observed geometric history, while the VLM extracts image--instruction task features. Task resampling and history projection combine these features into task--geometry history context $\mathcal C_t$ for local generation.}

\begin{figure*}[t]
\centering
\includegraphics[width=\textwidth]{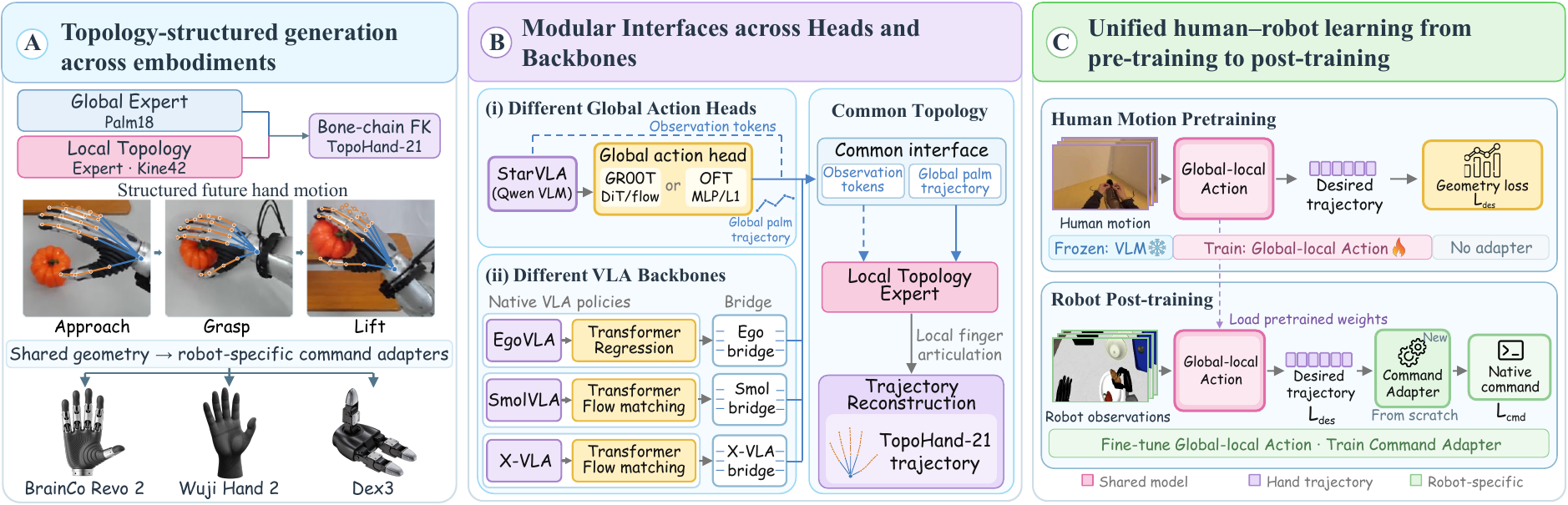}
\caption{\textbf{Structured generation and reuse.}
\revP{en_caption_a}{A: global--local generation} and native control. \revP{en_caption_b}{B:}
topology reuse across heads and backbones through model-specific bridges.
\revP{en_caption_c}{C:} robot post-training reuses human-pretrained geometry generation
and trains a new native Adapter.}
\label{fig:contributions}
\end{figure*}

\subsubsection{\revBlue{Coordinated global--local generation}}
\label{sec:local_generation}
\label{sec:modularity}

\noindent\revAuthor{\textbf{Global Expert.}} \revBlue{The Global Expert repurposes the VLA\textquotesingle s original full-hand action head to predict Palm18 wrist-pose trajectories $\mathbf G$ from visual--language features, current state, and motion history, concentrating capacity on global motion. The Local Topology Expert generates finger articulation conditioned on each future palm pose.}

\noindent\revAuthor{\textbf{Local Topology Expert.}} The local branch organizes angular displacements by finger and time using conditional flow matching~\citep{DBLP:conf/iclr/LipmanCBNL23}:
\begin{equation}
\mathbf v_\tau=v_\theta\big(\mathbf Z_\tau,\tau\mid
\mathbf G^{(\tau)},\mathcal C_t,\mathcal T_t\big).
\label{eq:palm2finger_flow}
\end{equation}
Here $\tau\in[0,1]$ is flow time; \revGreen{$\mathbf G^{(\tau)}$ \revReview{is the estimated clean future palm trajectory at flow time} $\tau$.} The endpoint $\mathbf Z_1=\{\mathbf z_k\}_{k=1}^{T}$ gives normalized displacements from the current pose. \revPurple{Each flow step refines the whole chunk, while $k$ indexes future control steps.}

\revAuthor{Figure~\ref{fig:tact_architecture} shows finger--time tokens combining noisy displacements, static palm and finger features, and same-slot palm embeddings with time and finger-identity codes. Each block updates them:}
\begin{equation}
\begin{aligned}
\widetilde{\mathbf H}^{\,r}
&=\mathcal A_f\!\left(\mathcal A_t\!\left(
\mathcal A_c(\mathbf H^r,\mathcal C_t)\right)\right),\\
\mathbf H^{r+1}
&=\operatorname{Fuse}\!\left(\widetilde{\mathbf H}^{\,r},\mathcal T_t\right).
\end{aligned}
\label{eq:local_decoder_block}
\end{equation}
\revAuthor{$\mathbf H^r$ denotes block-$r$ tokens. $\mathcal A_c$ cross-attends to task and motion-history memory $\mathcal C_t$, while $\mathcal A_t$ attends across all future slots per finger and $\mathcal A_f$ across fingers within a hand. $\operatorname{Fuse}$ reinjects static palm and finger features $\mathcal T_t$. \revYellow{\revReview{Hand decoders use independent weights but receive the same $\mathcal C_t$ and both palm plans.} This shared context provides coordination cues for generating each hand's articulation.}}

\subsubsection{\revBlue{Bone-chain reconstruction}}
\label{sec:kine42_design}

\revBlue{\revPurple{Native FK maps robot state to observed landmarks. As Figure~\ref{fig:action_representation}C illustrates, bone-chain FK combines predicted palm motion and finger articulation into future landmarks.} The Local Topology Expert predicts normalized angular displacements $\mathbf z_k$, \revReview{which give angular offsets} $\Delta\boldsymbol\kappa_k=S_\kappa\mathbf z_k$ and future angles $\boldsymbol\kappa_k=\boldsymbol\kappa_t+\Delta\boldsymbol\kappa_k$ after range and continuity processing, \revPurple{where $S_\kappa$ rescales angular displacements.} Segment directions follow $\mathbf d_{r,k}=\mathbf R_{r,k}(\boldsymbol\kappa_k)\bar{\mathbf d}_r$, with reference direction $\bar{\mathbf d}_r$ and cumulative rotation $\mathbf R_{r,k}$.}

\revBlue{For each finger chain, the anchor $\mathbf a$, bone lengths $L_r$, and scale $\rho_t$ come from $\mathcal M_t$ and remain fixed within the chunk. Starting at $\mathbf c_{0,k}=\mathbf a/\rho_t$, we accumulate normalized chain nodes and place them with the palm trajectory:}
\begin{equation}
\color{black}
\begin{aligned}
\mathbf c_{r,k}&=\mathbf c_{r-1,k}+(L_r/\rho_t)\mathbf d_{r,k},\\
\mathbf p_{r,k}&=\mathbf w_k+\rho_t\mathbf R_k\mathbf c_{r,k}.
\end{aligned}
\label{eq:desired_fk}
\end{equation}
\revBlue{\revPurple{\revReview{Here $\mathbf c_{r,k}$ is a normalized palm-local chain node, and $\mathbf p_{r,k}$ is its position at future step $k$ in the camera frame fixed at chunk start.}} Applying scale $\rho_t$ and wrist pose $(\mathbf w_k,\mathbf R_k)$ yields TopoHand-21 Desired ($\mathbf P$) for the Command Adapter.}

{\revPurple{To demonstrate that the representation preserves hand geometry, we reconstruct landmarks from target Palm18 and Kine42 via bone-chain FK and compare them with the originals.} \revReview{Appendix~\ref{app:reconstruction_fidelity} reports target-reconstruction errors of} 0.667--1.676\,mm across \revBlue{five unique hand morphologies.}} {\revReview{These millimeter-scale errors show that the factorized coordinates preserve hand geometry for trajectory supervision.}}

\subsection{\revBlue{Embodiment-specific command adaptation}}
\label{sec:command}

\revPurple{As Figure~\ref{fig:contributions}A shows, Desired specifies hand motion, while native control also depends on arm redundancy, drive coupling, and execution state. As Figure~\ref{fig:tact_architecture}C shows, we learn chunk-level command mapping from robot demonstrations, conditioned on execution context:}
\begin{equation}
\begin{aligned}
\mathbf F&=\revYellow{\operatorname{Encode}}
(\operatorname{sg}(\mathbf P),\mathcal E_t),\\
\mathbf U&=\revYellow{\operatorname{Bound}}
(\revYellow{\operatorname{Temporal}}(\mathbf F);\mathbf u_{t-1}).
\end{aligned}
\label{eq:command_adapter}
\end{equation}
\revYellow{Here $\revYellow{\operatorname{Encode}}$ fuses detached Desired and current geometry in palm-relative coordinates with measured-state history, issued-command history, and timing. Output dimensions, units, and bounds follow each robot's native interface.} A temporal Transformer models control relations within the chunk. Anchored at the last issued command $\mathbf u_{t-1}$, $\revYellow{\operatorname{Bound}}$ maps the readout to embodiment-specific control intervals. \revReview{Stop-gradient $\operatorname{sg}$ leaves Desired unchanged in the forward pass while blocking command-loss gradients to motion generation.} {\revReview{Geometric supervision thus guides motion generation, while the Adapter learns native control.}}

\subsection{\revBlue{Modular head and backbone interfaces}}
\label{sec:pluggable_interfaces}

Figure~\ref{fig:contributions}B illustrates how TopoDex connects to
different global action heads and VLA backbones. Model-specific bridges
extract task memory from native features or queries and convert global
outputs into shared palm coordinates. Local generation and bone-chain
reconstruction retain the same topology-structured design.

Qwen--GR00T and Qwen--OFT use the Qwen backbone within StarVLA. They retain their respective global generation
mechanisms~\citep{DBLP:journals/corr/abs-2503-14734,DBLP:journals/corr/abs-2502-19645} while using the same
Local Topology Expert design. EgoVLA,
SmolVLA~\citep{DBLP:journals/corr/abs-2506-01844}, and
X-VLA~\citep{DBLP:conf/iclr/ZhengLWLKFZZCZW26} also connect through model-specific bridges. \revPurple{Appendix~\ref{app:architecture}} details these bridges, sampling
schedules, and temporal parameterization.

\begin{figure*}[t]
\centering
\includegraphics[width=\textwidth]{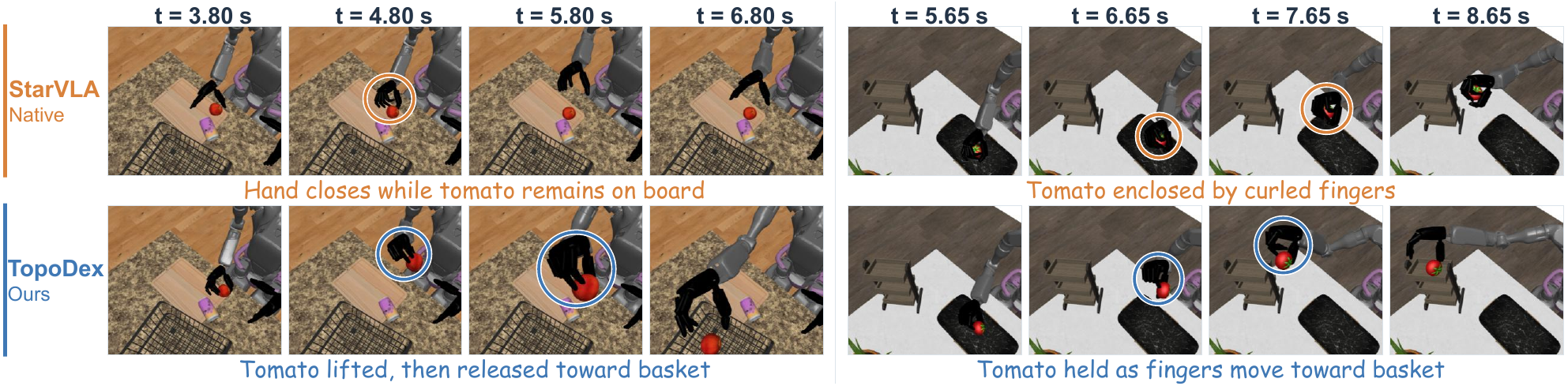}

\caption{\textbf{Tomato transfer on RoboCasa.}
{Left: the hands approach the object and close their fingers to grasp it. Right: grasp shapes during successful transfer. Within each panel, the two methods are shown at the same four time points, with 1\,s between adjacent frames.}}
\label{fig:simulation_execution}
\end{figure*}

\begingroup
\subsection{\revBlue{Learning across human and robot motion}}
\label{sec:loss}
\label{sec:robot_execution}
\noindent\revAuthor{\textbf{Shared motion supervision.}}
Human pretraining and robot post-training supervise motion in the same
TopoHand-21 Desired space. Robot demonstrations additionally provide
native-command supervision:
\begin{equation}
\mathcal L_{\mathrm{human}}=\mathcal L_{\mathrm{des}},\qquad
\mathcal L_{\mathrm{robot}}=\mathcal L_{\mathrm{des}}+\mathcal L_{\mathrm{cmd}}.
\label{eq:training_objectives}
\end{equation}

\noindent\revAuthor{\textbf{Human motion pretraining.}}
\revYellow{\revBlue{We use the full EgoDex dataset~\citep{DBLP:conf/iclr/HoqueHYSZ26} for human-motion pretraining.} Its hand-pose annotations are mapped to TopoHand-21 and parameterized as Palm18 and Kine42 for Desired supervision. The frozen VLM encodes images and episode-level task text. \revGreen{We train both the Global Expert and the Local Topology Expert with}}
\begin{equation}
\mathcal L_{\mathrm{des}}
=\revAuthor{\mathcal L_{\mathrm{palm}}}+\mathcal L_{\mathrm{kine}}
+\lambda_g\mathcal L_{\mathrm{geom}}.
\label{eq:desired_loss}
\end{equation}
\revAuthor{These terms supervise palm trajectories, local angular flow, and reconstructed landmarks.} \revBlue{The factorized representation separates palm placement from finger articulation, while geometric supervision keeps FK reconstruction consistent. As Figure~\ref{fig:contributions}C shows, this stage trains no Command Adapter.}

\noindent\revAuthor{\textbf{Robot post-training.}}
Robot demonstrations provide both Desired and native-command targets.
For a demonstrated command $\mathbf u_k^*$, native FK and semantic
landmark sampling construct the corresponding TopoHand-21 target:
\begin{equation}
\postdisplaypenalty=10000
\mathbf P_k^*
=\revYellow{\operatorname{Map}}\!\left(
\revYellow{\operatorname{FK}}(\mathbf u_k^*;\mathbf s_t)
\right).
\label{eq:action_side_target}
\end{equation}
Here $\mathbf s_t$ supplies the measured joint coordinates left unspecified
by the command, and $\revYellow{\operatorname{Map}}$ selects the shared landmarks
from the resulting link geometry. Platform-specific mappings and
missing-landmark construction are detailed in Appendix~\ref{app:robot}.
The demonstrated command itself supervises the Command Adapter through
\begin{equation}
\mathcal L_{\mathrm{cmd}}
=\mathcal L_{\mathrm{pos}}+\lambda_{\Delta}\mathcal L_{\Delta}
+\lambda_{\mathrm{FK}}\mathcal L_{\mathrm{FK}},
\label{eq:command_loss}
\end{equation}
\revPurple{The three terms supervise native command values, temporal increments, and geometric consistency under native FK. Native-FK targets are derived from demonstrated commands. Their gradients update only the Command Adapter.}

\revPurple{\revReview{During robot training with the default Qwen backbone, $\mathcal L_{\mathrm{des}}$ updates the VLM and both experts, while $\mathcal L_{\mathrm{cmd}}$ trains a new embodiment-specific Command Adapter, with or without human pretraining.}}
\revReview{Appendix~\ref{app:architecture} details training and gradient routing.}
\par\endgroup

\begingroup

\section{Experiments}
\label{sec:experiments}

\begin{figure*}[t]
\centering
\includegraphics[width=\textwidth]{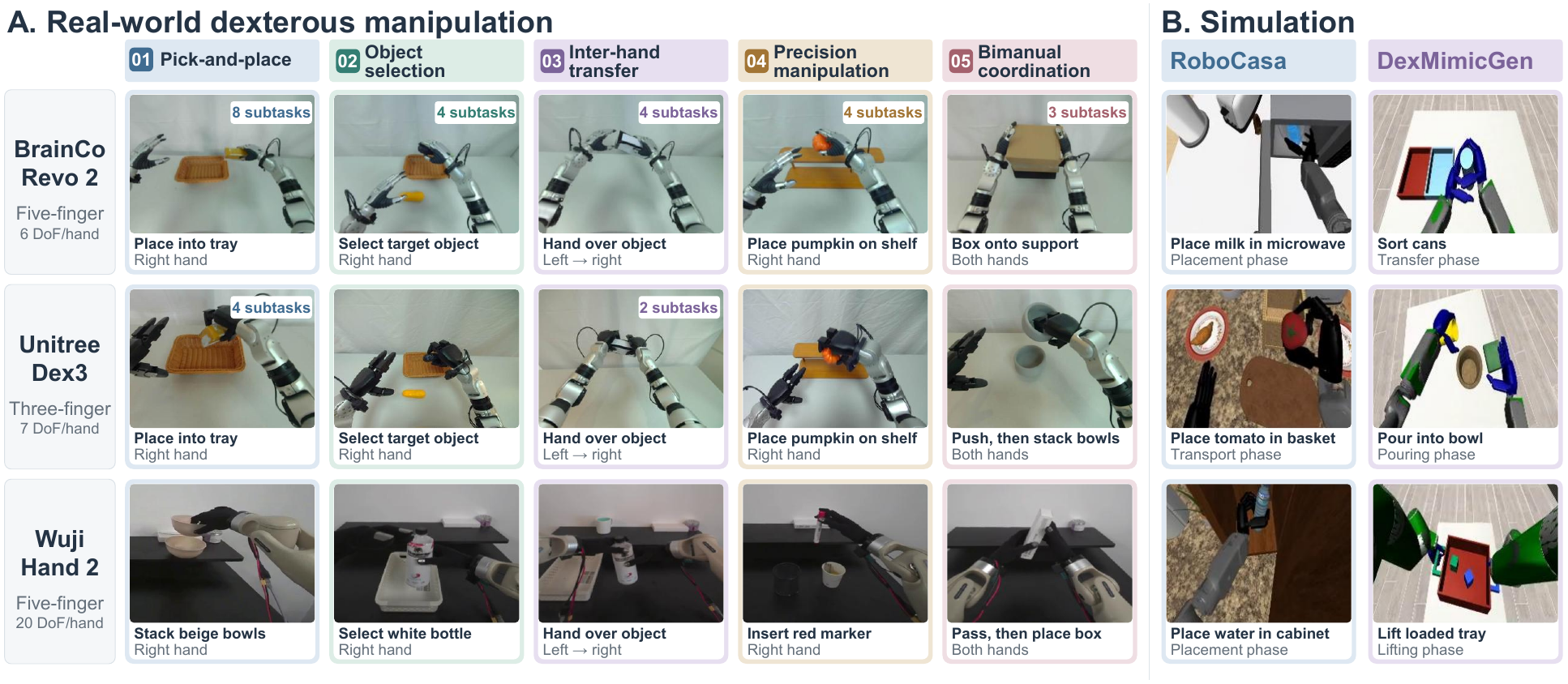}
\caption{\textbf{Task coverage across embodiments and environments.} \revBlue{Five categories span three robot platforms. Simulation uses RoboCasa and DexMimicGen. Subtask counts are shown for each category; an unlabeled category contains one subtask.}}
\label{fig:experiments_overview}
\end{figure*}

\subsection{\revBlue{Experimental setup}}
\label{sec:protocol}

\paragraph{Platforms and data}
\revPurple{We evaluate on RoboCasa GR-1 Tabletop's 24 tasks~\citep{DBLP:conf/rss/NasirianyMZPLJM24} and all six dexterous-hand tasks in DexMimicGen, using Panda/Inspire and Fourier GR-1~\citep{DBLP:conf/icra/JiangXLXWMFZ25}. Real-world platforms are G1/BrainCo, G1/Dex3, and Tianji/Wuji Hand~2, trained with 50 teleoperated demonstrations per subtask. By default, TopoDex integrates the Local Topology Expert into Qwen+GR00T-based StarVLA.}

\paragraph{Evaluation}
\revPurple{We use 50-step prediction/execution chunks (H50/E50), 20 real-world trials per subtask (up to 800 control steps each), and 50 matched simulation trials per task. SR measures autonomous completion of the full instruction within budget. Gains are absolute SR differences \revPP{in percentage points (pp)}. Appendices~\ref{app:data}, \ref{app:experiments}, and~\ref{app:robot} detail training and evaluation.}

\subsection{\revBlue{Structured generation across embodiments}}
\label{sec:robocasa_results}

\begin{table}[!b]

\begingroup
\captionsetup{hypcap=false,position=top}
\caption{{\textbf{Simulation SR (\%).} \revBlue{+Human denotes human pretraining. StarVLA uses Qwen+GR00T by default.} \revPP{Parentheses: gains in pp.}}}
\label{tab:simulation_main}
\small

\begin{tabular*}{\columnwidth}{@{\extracolsep{\fill}}lrr@{}}
\toprule
\textbf{Model} & \textbf{RoboCasa} & \textbf{DexMimicGen}\\
\midrule
{GR00T N1~\citep{DBLP:journals/corr/abs-2503-14734}} & {\revPurple{50.00}} & {\revData{66.50}}\\
Being-H0.7~\citep{DBLP:journals/corr/abs-2605-00078} & 49.20 & \resultblank\\
Xiaomi UCAG-P~\citep{DBLP:journals/corr/abs-2608-26058} & 62.00 & \resultblank\\
{EgoVLA~\citep{DBLP:journals/corr/abs-2507-12440}} & {48.75} & {\resultblank}\\
{SmolVLA~\citep{DBLP:journals/corr/abs-2506-01844}} & {34.58} & {\resultblank}\\
{X-VLA~\citep{DBLP:conf/iclr/ZhengLWLKFZZCZW26}} & {48.17} & {\resultblank}\\
\midrule
StarVLA & 56.08 & 68.00\\
\textbf{TopoDex} & 68.08\,(+12.00) & 72.33\,(+4.33)\\
\textbf{+Human} & \textbf{69.83}\,(+1.75) & \textbf{74.33}\,(+2.00)\\
\bottomrule
\end{tabular*}
\endgroup

\par\smallskip

\begingroup
\captionsetup{hypcap=false,position=top}
\caption{\revBlue{\textbf{Real-world SR (\%).} 50 training demos and 20 trials per subtask. Macro: five-category mean.} \revPP{Parentheses: gains in pp.}}
\label{tab:physical_main}
\small

\begin{tabular*}{\columnwidth}{@{\extracolsep{\fill}}l*{5}{r}@{\hspace{8pt}}r@{}}
\toprule
\textbf{Model} & \textbf{P\&P} & \textbf{Sel.} & \textbf{IHT} & \textbf{Prec.} & \textbf{Bim.} & \textbf{Macro}\\
\midrule
\multicolumn{7}{@{}l}{\textit{G1 / BrainCo {Revo~2}: 23 subtasks}}\\
StarVLA & 68.1 & 68.8 & 43.8 & 56.3 & 58.3 & 59.0\\
\textbf{TopoDex} & 75.0 & 77.5 & 61.3 & 67.5 & 65.0 & 69.3\,(+10.2)\\
\textbf{+Human} & 76.3 & 80.0 & 65.0 & 71.3 & 70.0 & 72.5\,(+3.3)\\
\midrule
\multicolumn{7}{@{}l}{\textit{G1 / Dex3: 9 subtasks}}\\
StarVLA & 71.3 & 70.0 & 45.0 & 65.0 & 55.0 & 61.3\\
\textbf{TopoDex} & 78.8 & 80.0 & 52.5 & 80.0 & 65.0 & 71.3\,(+10.0)\\
\textbf{+Human} & 80.0 & 80.0 & 57.5 & 80.0 & 70.0 & 73.5\,(+2.3)\\
\midrule
\multicolumn{7}{@{}l}{\textit{Tianji / Wuji {Hand~2}: 5 subtasks}}\\
StarVLA & 90.0 & 40.0 & 80.0 & 35.0 & 35.0 & 56.0\\
\textbf{TopoDex} & 95.0 & 50.0 & 90.0 & 55.0 & 50.0 & 68.0\,(+12.0)\\
\textbf{+Human} & \revData{95.0} & 50.0 & 95.0 & \revData{55.0} & 60.0 & 71.0\,(+3.0)\\
\bottomrule
\end{tabular*}
\endgroup

\end{table}

\noindent\textbf{Simulation.}
{Table~\ref{tab:simulation_main} reports robot-only SR gains from 56.08\% to 68.08\% (\revPP{+12.00~pp}) on RoboCasa and from 68.00\% to 72.33\% (\revPP{+4.33~pp}) on DexMimicGen.}

{Figure~\ref{fig:simulation_execution} complements these aggregate results with examples of palm--finger coordination.} In the left sequence, TopoDex aligns the wrist and encloses the tomato during approach, enabling the lift; StarVLA closes without securing it. In the right sequence, both methods transfer the tomato, but TopoDex adjusts its enclosure during transport while StarVLA uses a more curled grasp. {Together, the sequences illustrate coordinated palm placement and finger configuration during grasp formation and transport.}

\par
\noindent\textbf{{Real-world evaluation.}}\label{sec:diagnostics}
 {\revAuthor{For the tasks and platforms illustrated in Figure~\ref{fig:experiments_overview}, Table~\ref{tab:physical_main} shows that TopoDex improves all five task categories on each robot}, with category-macro SR gains of \revPP{10.2~pp}, \revPP{10.0~pp}, and \revPP{12.0~pp} on G1/BrainCo, G1/Dex3, and Tianji/Wuji, respectively. \revReview{Improvements span every task category across three platforms with different morphologies and control dimensions, supporting the applicability of TopoDex under embodiment-specific training.} \revPurple{BrainCo inter-hand transfer rises from 43.8\% to 61.3\%, and Wuji precision manipulation from 35.0\% to 55.0\%.}

 {\revReview{Both categories require coordinated palm and finger motion:} inter-hand transfer requires the receiving hand to establish a grasp as the other releases the object, while precision manipulation combines target alignment with an appropriate finger configuration. {\revBlue{\revGreen{Together, the simulation and real-world evaluations span five unique hand morphologies, supporting the applicability of the shared representation and topology-structured action generation.}}}}}

{\noindent\revAuthor{\textbf{Cross-embodiment task reuse.}}}\label{sec:adapter_transfer}
{Beyond embodiment-specific training, we test reuse of a frozen Desired generator with a target Command Adapter. In RoboCasa, we replace Fourier hands with Inspire hands while retaining the GR-1 body and 24-task suite. We train the Inspire Adapter on about 6,000 execution trajectories from 12 tasks: half the original data for those tasks and one quarter of the full dataset. Given Inspire observations and geometry, the frozen source model achieves \revData{51.00\%} SR overall and \revData{43.50\%} on the 12 tasks unseen by the Adapter.

{Table~\ref{tab:adapter_transfer} shows that combining BrainCo-trained TopoDex with an existing Dex3 Command Adapter trained on other subtasks achieves a mean SR of \revData{54.0\%} across five real-world task categories. Both components are frozen, with 20 trials per category and no Dex3 demonstrations of the evaluated subtasks. \revYellow{Together, these tests provide evidence that the shared geometric interface supports task reuse across embodiments.} {\revPurple{Appendix~\ref{app:data}} details evaluation protocols and same-embodiment reuse results.}}}

\begin{table}[!t]

\begingroup
\captionsetup{hypcap=false,position=top}
\caption{{\textbf{Cross-embodiment task reuse in the real world: SR (\%).} Five task categories, \revBlue{one subtask per category.}}}
\label{tab:adapter_transfer}
\small
\begin{tabular*}{\columnwidth}{@{\extracolsep{\fill}}lrrrrrr@{}}
\toprule
Execution & P\&P & Sel. & IHT & Prec. & Bim. & Mean\\
\midrule
BrainCo source & 75.0 & 70.0 & 65.0 & 70.0 & 65.0 & \textbf{69.0}\\
{Dex3 transfer} & {65.0} & {\revData{55.0}} & {50.0} & {\revData{55.0}} & {45.0} & {\textbf{\revData{54.0}}}\\
\bottomrule
\end{tabular*}
\endgroup

\end{table}
\subsection{\revBlue{Head and backbone modularity}}
\label{sec:head_modularity_results}

\revYellow{Table~\ref{tab:modularity} compares two integration settings. With the same Qwen backbone, we use GR00T flow matching or OFT regression for palm prediction and add a Local Topology Expert for articulation. The reconstructed Desired trajectories feed the Command Adapter, increasing SR by \revPP{12.00~pp} and \revPP{15.25~pp}, respectively.}

\revYellow{\revPurple{We next vary the VLA backbone while retaining the topology branch.} For EgoVLA, SmolVLA, and X-VLA, model-specific feature/query bridges connect native task features to the topology branch and adapt global readouts to the shared palm interface. \revReview{Each model retains its native generation mechanism for global palm prediction.} \revPurple{Appendix~\ref{app:architecture}} details the bridges and sampling schedules. SR improves by \revPP{12.00~pp}, \revPP{5.42~pp}, and \revPP{4.08~pp}, respectively. These gains support topology-structured motion generation across regression and flow-matching models.}

\subsection{\revBlue{Egocentric human manipulation pretraining}}
\label{sec:transfer_results}
{\revReview{We evaluate the effect of human-motion pretraining on robot manipulation.} The half-data setting retains all 24 tasks, testing transfer with fewer robot demonstrations. Table~\ref{tab:transfer_main} shows RoboCasa gains of \revPP{1.75~pp} for GR00T with full or half robot data and \revPP{3.33~pp} for OFT. Category-macro SR also rises by \revPP{3.3~pp}, \revPP{2.3~pp}, and \revPP{3.0~pp} on BrainCo, Dex3, and Wuji. Human pretraining closes nearly half the SR gap between the half-data and full-data robot-only models, supporting the use of shared hand geometry for learning with fewer robot demonstrations.}

\revAuthor{\revReview{Shared finger-chain supervision enables human-pretrained motion generators to initialize robot learning, while native control is learned from robot demonstrations.}}

\begingroup

\endgroup

\begin{table}[!t]
\begingroup
\captionsetup{hypcap=false,position=top}
\caption{\textbf{Matched head/backbone tests: RoboCasa SR (\%).}}
\label{tab:modularity}
\label{tab:modularity_heads}
\label{tab:modularity_backbones}
\small

\begin{tabular*}{\columnwidth}{@{\extracolsep{\fill}}lrrr@{}}
\toprule
\textbf{Configuration} & \textbf{Base} & \textbf{+TopoDex} & \revPP{$\boldsymbol\Delta$ (pp)}\\
\midrule
\rowcolor{topoblue!15}[0pt][\tabcolsep]
\multicolumn{4}{@{}l}{\textbf{{Global head: same Qwen backbone}}}\\
GR00T & 56.08 & \textbf{68.08} & +12.00\\
OFT & 54.42 & \textbf{69.67} & +15.25\\
\midrule
\rowcolor{topopurple!15}[0pt][\tabcolsep]
\multicolumn{4}{@{}l}{\textbf{VLA family: native head / bridge}}\\
EgoVLA & 48.75 & \textbf{60.75} & +12.00\\
SmolVLA & 34.58 & \textbf{40.00} & +5.42\\
X-VLA & 48.17 & \textbf{52.25} & +4.08\\
\bottomrule
\end{tabular*}
\endgroup

\par\smallskip
\begingroup
\captionsetup{hypcap=false,position=top}
\caption{\textbf{Human pretraining: SR (\%).} {+Human: human pretraining.}
50\%: half robot data; {real-world: category-macro} SR.}
\label{tab:transfer_main}
\label{tab:low_data}
\small

\begin{tabular*}{\columnwidth}{@{\extracolsep{\fill}}lrrr@{}}
\toprule
\textbf{Configuration} & \textbf{Robot-only} & \textbf{+Human} & \revPP{$\boldsymbol\Delta$ (pp)}\\
\midrule
\rowcolor{topoblue!15}[0pt][\tabcolsep]
\multicolumn{4}{@{}l}{\textbf{RoboCasa}}\\
GR00T & 68.08 & \textbf{69.83} & +1.75\\
GR00T, 50\% data & 64.33 & \textbf{66.08} & +1.75\\
OFT & 69.67 & \textbf{73.00} & +3.33\\
\rowcolor{topogreen!17}[0pt][\tabcolsep]
\multicolumn{4}{@{}l}{\textbf{{Robot} platforms (GR00T)}}\\
G1 / BrainCo & 69.3 & \textbf{72.5} & +3.3\\
G1 / Dex3 & 71.3 & \textbf{73.5} & +2.3\\
Tianji / Wuji Hand~2 & 68.0 & \textbf{71.0} & +3.0\\
\bottomrule
\end{tabular*}
\endgroup
\end{table}
\begin{table}
\begingroup
\captionsetup{hypcap=false,position=top}
\caption{{\textbf{Grouped ablations.} Tip/Acc.: Desired fingertip (mm) / full-hand acceleration (m/s$^2$) errors before adaptation. IK uses Full's Desired predictor. Full metrics: \revPurple{Appendix~\ref{app:experiments}}.}}
\label{tab:structure_ablation}
\small
\begin{tabular*}{\columnwidth}{@{\extracolsep{\fill}}lrrr@{}}
\toprule
\textbf{Variant} & \textbf{SR (\%)}$\uparrow$ & \textbf{Tip}$\downarrow$ & \textbf{Acc.}$\downarrow$\\
\midrule
\rowcolor{topoblue!15}[0pt][\tabcolsep]
\multicolumn{4}{@{}l}{\textbf{A. Observation structure}}\\
w/o Tree message passing & 65.17 & 49.180 & 3.799\\
Rewired observation tree & 65.92 & 49.009 & 3.769\\
w/o Topology history & 64.83 & 52.322 & 3.822\\
\midrule
\rowcolor{topopurple!15}[0pt][\tabcolsep]
\multicolumn{4}{@{}l}{\textbf{B. Generation structure}}\\
w/o Inter-finger interaction & 65.83 & 48.317 & 3.801\\
Cartesian Desired & 66.08 & \textbf{47.172} & 3.837\\
w/o palm conditioning & 65.00 & 49.215 & 3.644\\
\midrule
\rowcolor{topogreen!17}[0pt][\tabcolsep]
\multicolumn{4}{@{}l}{\textbf{C. Native execution}}\\
Adapter replaced by IK & 60.92 & --- & ---\\
\midrule
\textbf{Full} & \textbf{68.08} & 47.932 & \textbf{3.126}\\
\bottomrule
\end{tabular*}
\endgroup
\end{table}

\subsection{\revBlue{Ablating the structural mechanisms}}
\label{sec:ablation_results}
{We ablate observation structure, motion generation, and native execution. \revPurple{All trained variants share the data split, VLM initialization, and update budget.} Desired errors assess motion before adaptation. \revAuthor{Acceleration error measures agreement with demonstrated accelerations.} SR measures end-to-end completion.}

{\noindent\revAuthor{\textbf{Observation structure.}} Replacing tree message passing with a jointwise MLP or rewiring observation connectivity reduces SR to 65.17\% and 65.92\% and increases both errors. \revAuthor{Because rewiring preserves reconstruction geometry, this isolates the benefit of anatomical connectivity. \revGreen{To test geometric history, we repeat current geometry while retaining native-state and command histories. Tip error rises from 47.932 to 52.322\,mm and SR drops by \revPP{3.25~pp}, \revReview{showing the added value of geometric motion history.}}}}

{\noindent\revAuthor{\textbf{Generation structure.}} Removing inter-finger interaction reduces SR by \revPP{2.25~pp} and increases acceleration error, supporting joint finger modeling. Cartesian Desired replaces Kine42 angular prediction and fixed-length bone-chain FK with direct palm-local landmark prediction while retaining finger-wise flow and the Command Adapter. Although fingertip error improves to 47.172\,mm, acceleration error rises from 3.126 to 3.837\,m/s$^2$ and SR falls by \revPP{2.00~pp}, indicating that the angular bone-chain representation \revReview{better matches demonstrated accelerations and achieves higher task success.} \revBlue{The palm-conditioning ablation retains predicted palm trajectories for FK placement and removes only their conditioning input to the Local Topology Expert.} \revGreen{Relative to Full, removing palm conditioning increases both errors} and reduces SR to 65.00\%, showing that articulation benefits from future palm motion in addition to FK reconstruction.}

{\noindent\revAuthor{\textbf{Native execution.}} Replacing the Command Adapter with the specified IK executor reduces SR from 68.08\% to 60.92\%. \revPurple{Both runs use the same Desired predictor and initial scenes. The IK executor uses arm IK and fits hand landmarks within native joint limits. Later observations may diverge as issued commands differ.}}

{\revReview{The ablations support complementary roles} for structured motion and learned execution: topology, history, and palm--finger dependencies organize Desired trajectories, while the Adapter translates them into native commands.}

\endgroup
\par
\section{Conclusion}
\label{sec:conclusion}
\label{sec:extensions}

We presented TopoDex, a topology-structured action framework for dexterous-hand VLAs. Shared TopoHand-21 geometry coordinates palm motion and finger articulation through skeletal connectivity, palm-conditioned generation, and bone-chain reconstruction; embodiment-specific Command Adapters map trajectories to native controls. Across two simulation benchmarks and three robot platforms, TopoDex improves manipulation, with further gains from human-motion pretraining. \revYellow{These results support hand topology as a shared structural prior for VLA action generation, linking human-motion learning to native robot execution.}

\par



\typeout{TOPODEX-BODY-PAGES: \number\value{page}}
\par\medskip
\section*{\revBlue{LLM Usage Statement}}
OpenAI Codex assisted code development, manuscript drafting and translation, language editing, LaTeX layout, and figure preparation. Generative AI was not used to generate experimental data. \revBlue{All AI-assisted content was reviewed and verified by the authors, who take full responsibility for the manuscript and reported results.}

\typeout{TOPODEX-REFERENCE-START-PAGE: \number\value{page}}
{
\small
\nocite{DBLP:conf/aaai/BiWLTSSZ26,DBLP:conf/corl/KimPKXB0RFSVKBT24,DBLP:conf/corl/ZitkovichYXXXXW23,DBLP:conf/cvpr/GraumanWBCFGH0L22,DBLP:conf/cvpr/JiangLYHJDAWZ26,DBLP:conf/cvpr/LiuLJLWSLFWY22,DBLP:conf/cvpr/PavlakosSRKFM24,DBLP:conf/cvpr/ZhangXZMHBPYLYLTSZDGZZX26,DBLP:conf/cvpr/ZhengLLZWO0LZZ25,DBLP:conf/cvpr/ZhouBLYL19,DBLP:conf/eccv/GoswamiBFYZKRKL26,DBLP:conf/eccv/YuKC26,DBLP:conf/iccv/KwonTSBP21,DBLP:conf/iclr/HoqueHYSZ26,DBLP:conf/iclr/LipmanCBNL23,DBLP:conf/iclr/LiuWLTCWX0025,DBLP:conf/iclr/ZhangLSW26,DBLP:conf/iclr/ZhengLWLKFZZCZW26,DBLP:conf/icra/JiangXLXWMFZ25,DBLP:conf/icra/KareerPPMCWHX25,DBLP:conf/icra/MuYBJBLXP26,DBLP:conf/rss/BrohanBCCDFGHHH23,DBLP:conf/rss/GhoshWPBMDHK0LT24,DBLP:conf/rss/NasirianyMZPLJM24,DBLP:conf/rss/WenLS0D0A24,DBLP:journals/corr/abs-2408-11812,DBLP:journals/corr/abs-2410-24164,DBLP:journals/corr/abs-2502-19645,DBLP:journals/corr/abs-2503-14734,DBLP:journals/corr/abs-2506-01844,DBLP:journals/corr/abs-2507-12440,DBLP:journals/corr/abs-2507-15597,DBLP:journals/corr/abs-2511-17366,DBLP:journals/corr/abs-2511-21631,DBLP:journals/corr/abs-2602-13444,DBLP:journals/corr/abs-2602-16710,DBLP:journals/corr/abs-2602-16712,DBLP:journals/corr/abs-2603-01436,DBLP:journals/corr/abs-2603-16806,DBLP:journals/corr/abs-2604-05014,DBLP:journals/corr/abs-2605-00078,DBLP:journals/corr/abs-2606-10614,DBLP:journals/corr/abs-2606-10683,DBLP:journals/corr/abs-2606-12109,DBLP:journals/corr/abs-2606-16272,DBLP:journals/corr/abs-2607-03570,DBLP:journals/corr/abs-2608-03127,DBLP:journals/corr/abs-2608-04196,DBLP:journals/corr/abs-2608-14028,DBLP:journals/corr/abs-2608-26058,DBLP:journals/corr/abs-2609-02546,DBLP:journals/corr/abs-2609-05892,DBLP:journals/corr/abs-2609-21948,DBLP:journals/tog/0002TB17}

\bibliographystyle{ieeenat_appendix}
\bibliography{references,appendix-extra}
}

\fi

\ifdefined\TopoDexSupplementOnly
  \definecolor{revisionlightblue}{RGB}{65,155,210}
\DeclareRobustCommand{\revClarity}[1]{\textcolor{black}{#1}}
\definecolor{revisionteal}{RGB}{0,110,120}
\DeclareRobustCommand{\revConfig}[1]{\textcolor{black}{#1}}
\DeclareRobustCommand{\revReadability}[1]{\textcolor{black}{#1}}
\DeclareRobustCommand{\revSupplement}[1]{\textcolor{black}{#1}}
\DeclareRobustCommand{\revPurpose}[1]{\textcolor{black}{#1}}
\renewcommand{\paragraph}[1]{\vspace{.5em}\noindent\textbf{#1}}
\flushbottom
\setcounter{dbltopnumber}{2} 
\ifdefined\TopoDexSupplementOnly
\setcounter{equation}{10}
\fi
\setcounter{page}{1}
\ifdefined\TopoDexCombined
\renewcommand{\thepage}{S\arabic{page}} 
\fi
\appendix
\setcounter{figure}{0}
\setcounter{table}{0}
\renewcommand{\thefigure}{S\arabic{figure}}
\renewcommand{\thetable}{S\arabic{table}}
\renewcommand{\theHfigure}{supp.\arabic{figure}}
\renewcommand{\theHtable}{supp.\arabic{table}}
\twocolumn[{
\renewcommand\twocolumn[1][]{#1}
\maketitlesupplementary
\par\normalfont\normalsize
\begin{minipage}{\textwidth}
\color{black}\normalsize
Appendices~\ref{app:architecture}--\ref{app:experiments} cover architecture, evaluation protocols, and ablations. Appendices~\ref{app:reconstruction_fidelity} and~\ref{app:robot} detail representation fidelity and hand mappings. Appendix~\ref{app:dexjoco_handshape} evaluates hand-shape prediction and task success on DexJoCo; Appendix~\ref{app:grasp_simulation} examines grasp configurations and execution tracking.
\par\medskip
\textbf{Notation and representations.}\par\smallskip
\normalsize\renewcommand{\arraystretch}{1.0}
\begin{tabular}{@{}p{.13\textwidth}p{.23\textwidth}p{.58\textwidth}@{}}
\toprule
Symbol & Name & Meaning\\\midrule
\multicolumn{3}{@{}l}{\textbf{Observed inputs and context}}\\[2pt]
$\mathbf s_t$ & Native state & Measured robot state.\\
$\mathbf P_t$ & Current geometry & Observed TopoHand-21: 21 landmarks per hand.\\
$\mathcal M_t$ & Hand morphology & Anchors, bone lengths, reference axes, and scale.\\
$\mathcal T_t$ & Topology features & Encoded palm and finger geometry.\\
$\mathcal C_t$ & Generation context & Visual--language task features and geometric history.\\
$\mathcal E_t$ & Execution context & Measured state and causal state/command histories.\\
\midrule
\multicolumn{3}{@{}l}{\textbf{Generated motion and commands}}\\[2pt]
$\mathbf G_k$ & Palm18 & Future wrist positions and orientations of both hands.\\
$\boldsymbol\kappa_k$ & Kine42 & Future bone-chain angles: 21 coordinates per hand.\\
$\mathbf Z_1$ & Angular offsets & Normalized displacements from current angles.\\
$\mathbf P$ & Desired & Future TopoHand-21 landmarks reconstructed by FK.\\
$\mathbf U$ & Command & Native control commands produced by the Adapter.\\
\bottomrule\end{tabular}
\par\smallskip\small $t$: current control step; $k$: future step; $T$: chunk length; $\tau$: flow time.

\end{minipage}

\par\vspace{10pt}
}]

\section{Architecture and geometric reconstruction}
\label{app:architecture}
\revPurpose{TopoDex generates topology-structured hand motion in a shared geometric space and maps it to native robot commands.}
\revReadability{Native FK maps measured state to TopoHand-21, from which we extract morphology and encode topology. The Global Expert predicts Palm18, while the Local Topology Expert generates angular offsets conditioned on clean palm estimates, task/motion context, and topology. Both experts follow the sampling rules in Appendix~\ref{app:flow_execution}. Bone-chain FK combines Palm18 and Kine42 with observed morphology to reconstruct Desired. The Command Adapter maps Desired and execution context to native commands. The robot executes the configured command prefix, observes again, and replans.}

\begin{figure*}[tbp]
\centering\captionsetup{hypcap=false}
\includegraphics[width=\textwidth]{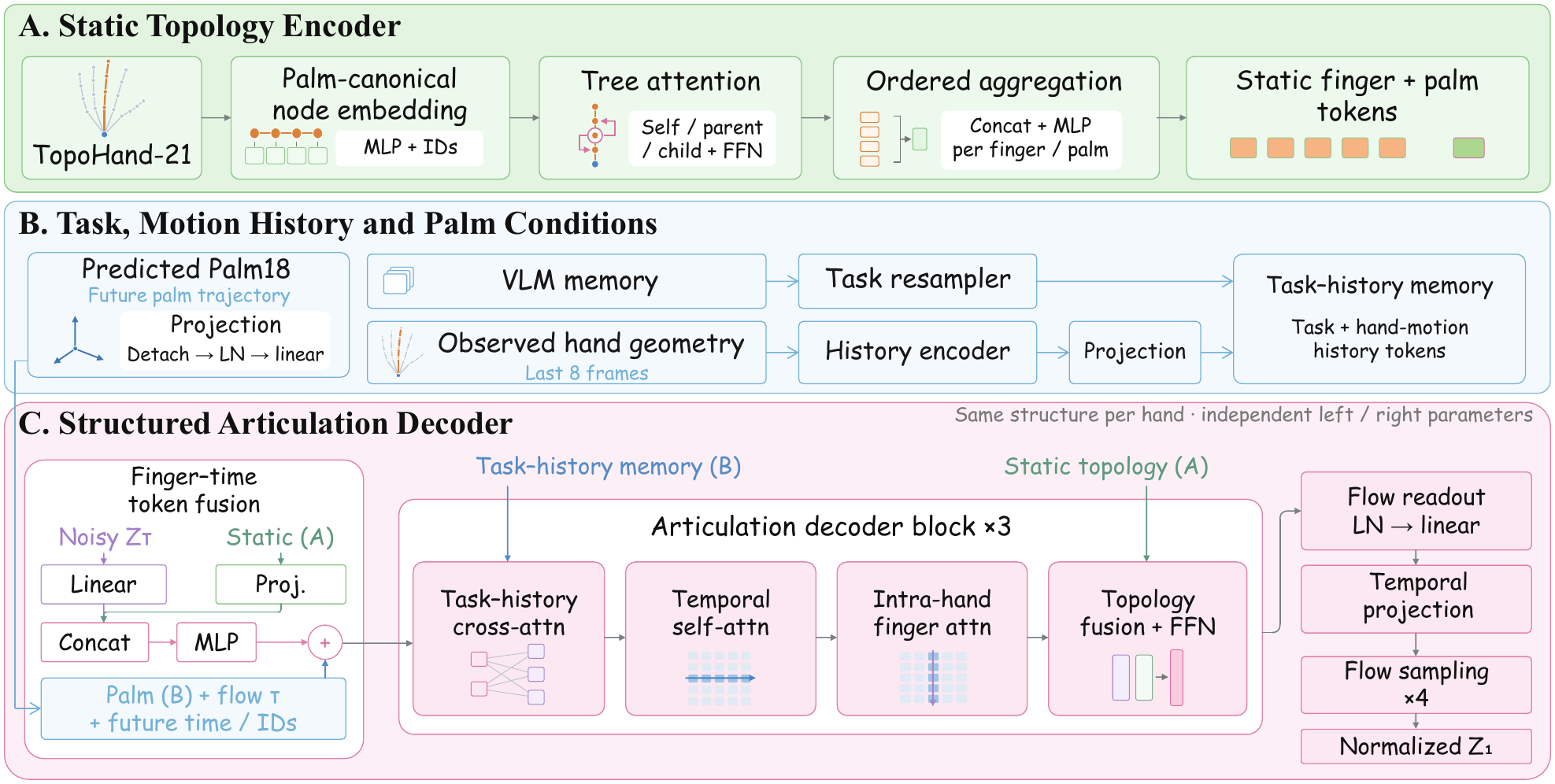}
\caption{\textbf{Local Topology Expert topology branch.} Tree encoding describes observed hand geometry; task and history memory plus aligned palm predictions condition local articulation generation. Temporal attention follows each digit through time, while finger attention coordinates the digits within a hand.}
\label{fig:supp_topology}
\end{figure*}
\subsection{From observed topology to coordinated motion}
\label{app:topology_encoder}
\revPurpose{Figure~\ref{fig:supp_topology} shows how topology, motion history, and task context condition local articulation. Tree attention encodes relations along connected bones, while ordered pooling preserves each node's position along its finger chain. Table~\ref{tab:module_configuration} gives the default configuration.}

\paragraph{Encoding structure.}
Palm-local node descriptors combine position, parent-relative bone vectors, normalized length, and log scale. An MLP and hand/finger/depth/identity embeddings produce tokens. Tree attention connects self, parent, and child nodes with directional biases. Hands share encoder weights but form separate trees. Ordered base-to-tip pooling yields five finger tokens and a wrist/base summary yields one palm token. Anchors, axes, and lengths come directly from observations.

\paragraph{Coordinating motion.}
\label{app:palm2finger_implementation}
Future-slot/digit tokens combine noisy articulation, static features, and projected bimanual palm predictions. Each layer reads task/history memory, attends through time along a digit, then exchanges information between fingers. Fingertip-distance biases favor nearby digits. Separate left/right decoders share task memory and bimanual palm conditions, without direct cross-hand finger edges. Temporal attention spans the predicted chunk.

\revPurpose{The History Encoder encodes the last eight observed hand geometries to capture recent palm and finger motion.} Task resampling uses eight queries, and motion/command prediction uses 50 slots. Modules use dropout 0.1; the Adapter's state/motion encoders use 192-dimensional intermediate features.

\begin{table}[!tbp]
\centering

\captionsetup{hypcap=false}\caption{\textbf{Default Qwen/GR00T module configuration.}}
\label{tab:module_configuration}
\small
\begin{tabular*}{\columnwidth}{@{\extracolsep{\fill}}lrrr@{}}
\toprule
Module & Width & Layers & Heads\\\midrule
Topology Encoder & 128 & 1 & 4\\
History Encoder & 256 & 2 & 8\\
Task Resampler & 256 & 1 & 8\\
Local Topology Expert & 256 & 3 & 8\\
Command Adapter & 384 & 3 & 8\\
\bottomrule
\end{tabular*}

\end{table}

\subsection{Articulation coordinates and bone-chain FK}
\label{app:kine42_design}
Figure~\ref{fig:supp_fk} expands the reconstruction in Figure~\ref{fig:action_representation}. Palm18 specifies bimanual wrist positions and 6D rotations; Kine42 specifies 21 articulation coordinates per hand.

\paragraph{Articulation coordinates.}
Non-thumb digits use base flexion and abduction plus two distal hinge angles. The thumb adds twist, which rotates its downstream flexion plane around the first moving bone to enable opposition. For unit bone direction $\mathbf d_1$, initial hinge axis $\mathbf h^0$, and rotation $\operatorname{Rot}(\mathbf a,\theta)$ about unit axis $\mathbf a$,
\begin{equation}
\begin{aligned}
\mathbf h&=\operatorname{Rot}(\mathbf d_1,\revYellow{\phi})\mathbf h^0,\\
\mathbf d_2&=\operatorname{Rot}(\mathbf h,\gamma)\mathbf d_1,\qquad
\mathbf d_3=\operatorname{Rot}(\mathbf h,\delta)\mathbf d_2.
\end{aligned}
\label{eq:kine42_hinges}
\end{equation}
Here $\phi$ is thumb twist and $\gamma,\delta$ are distal hinge angles. Non-thumb digits set $\phi=0$. Base flexion and abduction determine $\mathbf d_1$, giving five thumb coordinates and four per other digit.

\begin{figure*}[tbp]
\centering
\includegraphics[width=\textwidth]{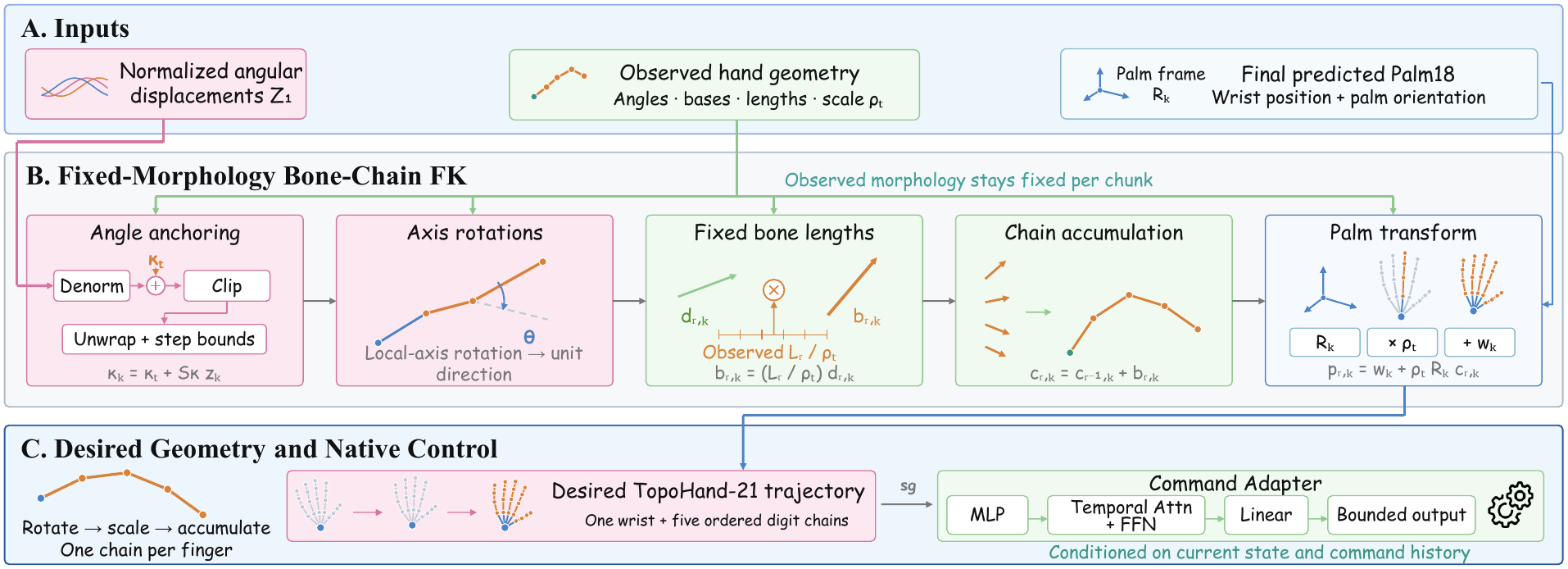}
\captionsetup{hypcap=false}
\caption{\revYellow{\textbf{Trajectory reconstruction.}} Angular displacements determine articulation, current morphology supplies fixed anchors and bone lengths, and the palm trajectory places the reconstructed skeleton in the scene. The resulting TopoHand-21 trajectory is the input to native command adaptation.}
\label{fig:supp_fk}
\end{figure*}
\paragraph{Reconstructing the hand.}
\revClarity{Observed base anchors $\mathbf a_f$, bone lengths $L_{f,r}$, and wrist-to-base scale $\rho_t$ remain fixed within the chunk.}
\begin{equation}
\begin{aligned}
\mathbf c_{f,0,k}&=\mathbf a_f/\rho_t,\\
\mathbf c_{f,r,k}&=\mathbf c_{f,r-1,k}+(L_{f,r}/\rho_t)\mathbf d_{f,r,k},\quad r=1,2,3,\\
\widehat{\mathbf p}_{f,r,k}&=\widehat{\mathbf w}_k+
\rho_t\widehat{\mathbf R}_k\mathbf c_{f,r,k}.
\end{aligned}
\label{eq:kine42_chain_reconstruction}
\end{equation}
\revClarity{For each finger, we start at its base anchor $\mathbf a_f$ and follow each bone direction $\mathbf d_{f,r,k}$ by the corresponding length $L_{f,r}$, obtaining palm-local coordinates $\mathbf c_{f,r,k}$ normalized by $\rho_t$. Restoring scale and applying the predicted wrist rotation $\widehat{\mathbf R}_k$ and position $\widehat{\mathbf w}_k$ gives the reference-frame landmarks $\widehat{\mathbf p}_{f,r,k}$. Articulation therefore determines chain shape, fixed bone lengths determine size, and palm pose determines overall placement and orientation.}

\paragraph{Trajectory coordinates and supervision.}
Each row of $\mathbf Z$ represents angular displacement from the current articulation at a future control step. Angular scales convert it to physical offsets:
\begin{equation}
\widehat{\Delta\boldsymbol\kappa}=\widehat{\mathbf Z}\mathbf S_\kappa,\qquad
\widehat{\boldsymbol\kappa}=\mathcal Q_{\boldsymbol\kappa_t}
(\mathbf1\boldsymbol\kappa_t^{\top}+\widehat{\Delta\boldsymbol\kappa}).
\label{eq:angular_reconstruction}
\end{equation}
\revClarity{$\mathbf S_\kappa$ converts the normalized prediction $\widehat{\mathbf Z}$ into physical angular offsets, which are added to the current angles $\boldsymbol\kappa_t$ to obtain future articulation. $\mathcal Q$ resolves discontinuities caused by angular periodicity and constrains angular ranges and changes between consecutive steps.}

\begin{table*}[!tbp]
\centering\small
\caption{\textbf{Backbone-specific topology bridges.} Native prediction rules are retained while the conditioning and readout interfaces are adapted.}
\label{tab:backbone_bridge_summary}
\begin{tabular*}{\textwidth}{@{\extracolsep{\fill}}p{0.13\textwidth}p{0.32\textwidth}p{0.49\textwidth}@{}}
\toprule
\textbf{Backbone} & \textbf{Native global model} & \textbf{Topology conditioning interface}\\\midrule
EgoVLA & Split decoder; direct regression & Projected \revAuthor{motion-context tokens} appended to decoder memory.\\
SmolVLA & Action expert; velocity flow & \revAuthor{Motion context in expert suffix}; observation-only memory shared by the VLM prefix and Local Topology Expert.\\
{X-VLA} & {Soft-prompted Transformer; flow matching} & Projected \revAuthor{motion-context tokens} extend Florence features at the action head's conditioning input.\\
\bottomrule\end{tabular*}
\end{table*}
\subsection{Motion generation across action heads and backbones}
\label{app:flow_execution}
\revPurpose{Local articulation is conditioned on the estimated palm trajectory, allowing finger motion to account for the intended palm movement. The global head retains its native generation rule, so the same conditioning design can be used with flow-matching and regression heads.}

\paragraph{Sampling.}
\revClarity{The Local Topology Expert uses four flow-sampling steps across all evaluated action heads and VLA backbones.}
In the default flow-matching configuration, global and local trajectories use independent noise and share flow time $\tau$. The estimated clean palm trajectory conditions local velocity:
\begin{equation}
\begin{aligned}
\widehat{\mathbf G}^{(\revYellow{\tau})}&=\mathbf G_{\revYellow{\tau}}+(1-\revYellow{\tau})\mathbf V_{\revYellow{\tau}}^G,\\
\mathbf V_{\revYellow{\tau}}^\kappa&=v_\theta(\mathbf Z_{\revYellow{\tau}},\revYellow{\tau}\mid
\widehat{\mathbf G}^{(\revYellow{\tau})},\mathcal C_t,\mathcal T_t).
\end{aligned}
\label{eq:global_clean_endpoint}
\end{equation}
$\mathbf G_\tau$ and $\mathbf Z_\tau$ are global and angular-displacement trajectories; $\mathcal C_t$ contains task/history context and $\mathcal T_t$ describes topology. \revReadability{In this configuration, both velocities are evaluated before either trajectory is updated. OFT~\citep{DBLP:journals/corr/abs-2502-19645} fixes its regressed palm trajectory during local sampling. Flow time indexes refinement, independently of physical execution time.}

\paragraph{Backbone bridges.}
\label{app:backbone_bridges}
\revPurpose{To apply the topology branch across VLA backbones, we connect each backbone's motion context and palm prediction to the Local Topology Expert, as summarized in Table~\ref{tab:backbone_bridge_summary}.} All three retain their native global prediction rules, adapt their readouts to shared geometry, and supply motion context to the Local Topology Expert. RoboCasa appends three waist targets to Palm18 as Global21; hand reconstruction uses Palm18 and Kine42.

EgoVLA~\citep{DBLP:journals/corr/abs-2507-12440} converts absolute rotations to the common palm convention and follows global regression with local flow. \revConfig{SmolVLA~\citep{DBLP:journals/corr/abs-2506-01844} preserves ten-step velocity integration for global palm prediction and aligns local updates with clean palm estimates.} Its block mask isolates condition tokens from noisy actions, allowing observation-only memory to be shared with the local expert. \revConfig{X-VLA retains ten flow-matching steps for global palm prediction in its soft-prompted Transformer~\citep{DBLP:conf/iclr/ZhengLWLKFZZCZW26}}; action-mixed hidden states are not reused as observation-only memory. Across the bridges, native command losses train the Adapter through a detached Desired interface.
\begin{table*}[!tbp]
\centering\small\color{black}
\caption{\revPurpose{\textbf{Reference RoboCasa training losses.} Command losses update only the Adapter.}}
\label{tab:loss_definitions}
\begin{tabular*}{\textwidth}{@{\extracolsep{\fill}}p{.13\textwidth}p{.70\textwidth}r@{}}
\toprule
Term & Supervision and computation & Weight\\\midrule
$\mathcal L_{\mathrm{palm}}$ & \revPurpose{Palm trajectories, using the selected global head's native training objective.} & $1$\\
$\mathcal L_{\mathrm{kine}}$ & \revPurpose{Mean squared error between predicted and target flow velocities for normalized angular displacements.} & $1$\\
$\mathcal L_{\mathrm{geom}}$ & \revPurpose{Smooth L1 ($\beta=0.01$) between reconstructed and target TopoHand-21 coordinates, with higher weights on the wrist and fingertips.} & $0.2$\\
$\mathcal L_{\mathrm{pos}}$ & \revPurpose{Smooth L1 ($\beta=0.05$) between predicted and demonstrated command displacements relative to the last issued command.} & $1$\\
$\mathcal L_{\Delta}$ & \revPurpose{Smooth L1 ($\beta=0.02$) between predicted and demonstrated command increments; the first increment starts from the last issued command.} & $0.2$\\
$\mathcal L_{\mathrm{FK}}$ & \revPurpose{Weighted Smooth L1 ($\beta=0.01$) between elbow, wrist, palm, and fingertip positions obtained by applying native FK to predicted and demonstrated commands in the same measured state.} & $0.2$\\
\bottomrule
\end{tabular*}
\end{table*}
\subsection{Native adaptation and training}
The Command Adapter maps detached Desired geometry, relative motion features, measured state, and causal command history to bounded native commands. RoboCasa uses arm/hand joint commands and waist control; DexMimicGen uses absolute end-effector poses and native hand commands.

\paragraph{Learning shared geometry and native control.}
The Desired geometry loss reaches both experts through bone-chain FK. Source VLM/history features and clean palm estimates are detached on their local conditioning paths, while their projections remain trainable. Command losses stop at Desired and update the Adapter, including through fixed native FK. This separates shared motion supervision from embodiment-specific command learning.

\label{sec:curricula}
\revPurpose{Human pretraining freezes the VLM and trains both experts for 100K updates. Robot training jointly learns shared motion prediction and native command generation, using human-pretrained prediction weights when available. The default Qwen configuration fine-tunes the VLM, both experts, and a new Command Adapter; other backbones retain their native training policies. In the reference RoboCasa configuration, the Adapter initially receives ground-truth Desired constructed from demonstration commands. This lets it first learn the geometry-to-command mapping using reliable geometric inputs. The inputs then gradually switch to predicted Desired, exposing the Adapter to the motion predictions it will receive during execution. RoboCasa and DexMimicGen use a 50K-update budget. }\revConfig{Real-world models on BrainCo, Dex3, and Wuji are trained for 30K updates.} \revPurpose{Table~\ref{tab:training_configuration} summarizes the reference configuration and this input schedule.}

\paragraph{Bounded command output.}
For the reference RoboCasa Adapter, let $a_j$ be the last issued command clipped to $[l_j,h_j]$ and $v_{k,j}=\tanh r_{k,j}$ the decoder output. Then
\begin{equation*}
\begin{aligned}
\widehat u_{k,j}=a_j
&+\max(v_{k,j},0)(h_j-a_j)\\
&+\min(v_{k,j},0)(a_j-l_j).
\end{aligned}
\end{equation*}
Each slot uses the remaining range on either side of the same anchor, keeping commands bounded without accumulating predicted increments. In DexMimicGen, Panda converts target poses to relative OSC commands, whereas GR-1 retains absolute end-effector poses. A chunk-fixed camera frame preserves targets under camera motion; platform mappings are detailed in Appendix~\ref{app:robot}.

\begingroup
\clubpenalty=10000
\paragraph{Training losses.}
Human pretraining uses only shared motion supervision, whereas robot-only training and robot post-training after human pretraining use both motion and command supervision:
\begin{equation}
\mathcal L_{\mathrm{human}}=\mathcal L_{\mathrm{des}},\qquad
\mathcal L_{\mathrm{robot}}=\mathcal L_{\mathrm{des}}+\mathcal L_{\mathrm{cmd}}.
\label{eq:supp_training_stage_losses}
\end{equation}
Table~\ref{tab:loss_definitions} lists the component losses and weights for the reference RoboCasa configuration. Angle brackets denote aggregation over valid samples, future steps, and supervised components using the corresponding weights and masks.

\paragraph{Motion supervision.}
In the default GR00T configuration, both palm trajectories and normalized angular displacements use flow-matching supervision. For either target $X^*\in\{G^*,Z^*\}$, noise $X_0$ is interpolated with the target at flow time $\tau$:
\begin{equation}
X_\tau=(1-\tau)X_0+\tau X^*.
\label{eq:supp_loss_interpolation}
\end{equation}
The two experts minimize
\begin{equation}
\begin{aligned}
\mathcal L_{\mathrm{palm}}&=\operatorname{MSE}(\widehat V_G,G^*-G_0),\\
\mathcal L_{\mathrm{kine}}&=\operatorname{MSE}(\widehat V_Z,Z^*-Z_0).
\end{aligned}
\label{eq:supp_motion_losses}
\end{equation}
Other global heads retain their native training objectives.

Predicted palm motion and articulation are reconstructed into TopoHand-21 landmarks $\widehat{\mathbf P}$. Let $\operatorname{SL1}_\beta$ denote Smooth L1 with transition threshold $\beta$. The geometry loss compares reconstructed landmarks with demonstration targets:
\begin{equation}
\mathcal L_{\mathrm{geom}}=\left\langle\operatorname{SL1}_{0.01}(\widehat{\mathbf P}-\mathbf P^*)\right\rangle_w.
\label{eq:supp_geometry_loss}
\end{equation}
Coordinates are measured in meters; $w$ assigns greater weights to wrists and fingertips.

\paragraph{Command supervision.}
Predicted and demonstrated commands are expressed relative to the last issued command $\mathbf u_{t-1}$ and normalized element-wise by native control ranges $\mathbf r$:
\begin{equation}
\widehat{\mathbf d}_k=\frac{\widehat{\mathbf u}_k-\mathbf u_{t-1}}{\mathbf r},\qquad
\mathbf d_k^*=\frac{\mathbf u_k^*-\mathbf u_{t-1}}{\mathbf r}.
\label{eq:supp_normalized_commands}
\end{equation}
Setting $\widehat{\mathbf d}_0=\mathbf d_0^*=\mathbf 0$, we supervise command values and successive increments through
\begin{equation}
\begin{aligned}
\mathcal L_{\mathrm{pos}}&=\left\langle\operatorname{SL1}_{0.05}(\widehat{\mathbf d}_k-\mathbf d_k^*)\right\rangle,\\
\mathcal L_{\Delta}&=\Big\langle\operatorname{SL1}_{0.02}\Big[
(\widehat{\mathbf d}_k-\widehat{\mathbf d}_{k-1})\\
&\hspace{5.4em}-(\mathbf d_k^*-\mathbf d_{k-1}^*)\Big]\Big\rangle.
\end{aligned}
\label{eq:supp_command_losses}
\end{equation}
The thresholds apply to range-normalized errors, and the first increment starts from the last issued command.

Native FK additionally compares elbow, wrist, palm, and fingertip positions obtained from predicted and demonstrated commands under the same measured state:
\begin{equation}
\begin{aligned}
\mathcal L_{\mathrm{FK}}=\Big\langle\operatorname{SL1}_{0.01}\Big[&\operatorname{FK}_e(\widehat{\mathbf U};\mathbf s_t)\\
&-\operatorname{FK}_e(\mathbf U^*;\mathbf s_t)\Big]\Big\rangle_w.
\end{aligned}
\label{eq:supp_native_fk_loss}
\end{equation}
Positions are measured in meters, with weights assigned to the selected body sites. All three command losses update only the Command Adapter.
\endgroup

\begin{table*}[!tbp]
\centering

\caption{{\textbf{Reference training configuration.} Qwen/GR00T RoboCasa implementation; restricted-task Adapter settings are specified in Section~\ref{app:adapter_transfer}.}}
\label{tab:training_configuration}
\small
\begin{tabular}{@{}p{.24\textwidth}p{.71\textwidth}@{}}
\toprule
\textbf{Setting} & \textbf{Configuration}\\
\midrule
VLM initialization & Qwen3-VL-4B-Instruct~\citep{DBLP:journals/corr/abs-2511-21631}\\
Robot training data & 22,798 training / 1,200 validation demonstrations; 24 tasks\\
Half-data comparison & 11,399 training demonstrations across all 24 tasks\\
Robot update budget & 50K; VLM and action modules trainable\\
\revPurpose{Batch / devices} & \revPurpose{8 GPUs; batch size 32 per GPU.}\\
\revReadability{Image input} & \revReadability{One current egocentric RGB view per window, resized to $224\times224$}\\
\revSupplement{History} & \revSupplement{Eight observed states; eight commands ending at $t-1$}\\
Optimizer & AdamW; $\beta=(0.9,0.95)$; $\epsilon=10^{-8}$; weight decay $10^{-8}$\\
Learning rates & VLM $10^{-5}$; action modules $10^{-4}$; other trainable parameters $3\times10^{-5}$\\
Schedule & 5K warmup; cosine decay; minimum rate $5\times10^{-7}$; gradient norm clipped at 1\\
\revReadability{Geometric losses} & \revReadability{Unit palm/articulation weights; geometry weight $\lambda_g=0.2$}\\
Command losses & Unit position weight; $\lambda_\Delta=\lambda_{\rm FK}=0.2$\\
\revPurpose{Adapter input (Desired)} & Ground truth for 3K updates; ground-truth selection probability decays to zero over the next 5K\\
Rollout & 20\,Hz; H50/E50; four flow steps; 720 control steps; 50 seeds per task\\
\bottomrule
\end{tabular}
\end{table*}

\section{\revPurpose{Data and evaluation protocols}}
\label{app:data}
The following protocols distinguish learning with fewer demonstrations from reusing a command mapping on new tasks or a different hand. Episodes are split before window sampling, and normalization uses training data only. Measured history includes time $t$; command history ends at $t-1$.

\subsection{\revPurpose{Simulation evaluation and per-task results}}
\label{app:simulation_results}
\paragraph{Training and evaluation.}
Table~\ref{tab:training_configuration} summarizes the RoboCasa~\citep{DBLP:conf/rss/NasirianyMZPLJM24} setup. \revPurpose{Its half-data comparison retains all 24 tasks and the same update budget.}

Human pretraining uses the complete official EgoDex~\citep{DBLP:conf/iclr/HoqueHYSZ26} training collection, split into training and validation episodes before sampling. Aligned egocentric images and episode descriptions condition the VLM, while hand landmarks supply Desired targets.

DexMimicGen~\citep{DBLP:conf/icra/JiangXLXWMFZ25} uses 5,812 training and 306 held-out trajectories across Can Sort, Coffee, Pouring, Box Cleanup, Drawer Cleanup, and Lift Tray. These are its six dexterous-hand tasks. Replay initializations include training-source and held-out demonstrations. Each task uses 50 trials at 20\,Hz with H50/E50 and a 500-step limit.

\paragraph{Baseline sources.}
The first three rows of Table~\ref{tab:simulation_main} are published results. GR00T N1~\citep{DBLP:journals/corr/abs-2503-14734} reports 50.0\% on the 24-task RoboCasa GR-1 Tabletop suite and 66.5\% on all nine DexMimicGen tasks, with 100 demonstrations per task. Our DexMimicGen evaluation uses the six tasks above. EgoVLA, SmolVLA, X-VLA, and StarVLA~\citep{DBLP:journals/corr/abs-2604-05014} are local reproductions with action outputs adapted to our native control interfaces.
\par
\paragraph{Per-task results.}
\revPurpose{Tables~\ref{tab:rc_per_task} and~\ref{tab:dx_per_task} detail the main simulation results under the 50K-update training budget, with 50 trials per task.}

\begin{table*}[!tbp]
\centering\small\color{black}
\caption{\revGreen{\textbf{RoboCasa per-task results.} Robot-only TopoDex, 50 trials per task. Overall SR is 68.08\% (817/1,200).}}
\label{tab:rc_per_task}
\begin{minipage}[t]{.485\textwidth}\centering\small\color{black}
\begin{tabular*}{\linewidth}{@{\extracolsep{\fill}}lrr@{}}\toprule
Task & Successes & SR (\%)\\\midrule
01 Cup to drawer (close) & \revPurple{17/50} & \revPurple{34.00}\\
02 Potato to microwave (close) & \revPurple{38/50} & \revPurple{76.00}\\
03 Milk to microwave (close) & \revPurple{36/50} & \revPurple{72.00}\\
04 Bottle to cabinet (close) & 28/50 & 56.00\\
05 Wine to cabinet (close) & 11/50 & 22.00\\
06 Can to drawer (close) & \revPurple{37/50} & \revPurple{74.00}\\
07 Cutting board to basket & \revPurple{45/50} & \revPurple{90.00}\\
08 Cutting board to cardboard box & \revPurple{39/50} & \revPurple{78.00}\\
09 Cutting board to pan & \revPurple{41/50} & \revPurple{82.00}\\
10 Cutting board to pot & 39/50 & 78.00\\
11 Cutting board to tiered basket & 34/50 & 68.00\\
12 Placemat to basket & 37/50 & 74.00\\
\bottomrule\end{tabular*}\end{minipage}
\hfill
\begin{minipage}[t]{.485\textwidth}\centering\small\color{black}
\begin{tabular*}{\linewidth}{@{\extracolsep{\fill}}lrr@{}}\toprule
Task & Successes & SR (\%)\\\midrule
13 Placemat to bowl & \revPurple{35/50} & \revPurple{70.00}\\
14 Placemat to plate & 37/50 & 74.00\\
15 Placemat to tiered shelf & \revPurple{29/50} & \revPurple{58.00}\\
16 Plate to bowl & \revPurple{39/50} & \revPurple{78.00}\\
17 Plate to cardboard box & 31/50 & 62.00\\
18 Plate to pan & 32/50 & 64.00\\
19 Plate to plate & 38/50 & 76.00\\
20 Tray to cardboard box & \revPurple{31/50} & \revPurple{62.00}\\
21 Tray to plate & 36/50 & 72.00\\
22 Tray to pot & 37/50 & 74.00\\
23 Tray to tiered basket & 38/50 & 76.00\\
24 Tray to tiered shelf & \revPurple{32/50} & \revPurple{64.00}\\
\bottomrule\end{tabular*}\end{minipage}
\end{table*}

\subsection{RoboCasa adapter reuse}
\label{app:adapter_transfer}
\revPurpose{We test whether an Adapter trained on a subset of tasks can execute Desired trajectories for other tasks. The Desired predictor is trained on all 24 tasks and remains frozen, isolating the reuse of the geometry-to-command mapping beyond the Adapter's training tasks.}

\revClarity{Each training task uses 1,000 demonstrations, giving 6,000 and 12,000 demonstrations for the six-task and 12-task settings, respectively.} Each Adapter starts from random initialization and trains for 30K updates on command-derived Desired targets, without loading the VLM or Desired predictor.

\begin{table}[!t]
\centering

\centering\small\color{black}
\caption{\revGreen{\textbf{DexMimicGen per-task SR (\%).} Each entry uses 50 trials. +Human denotes human pretraining.}}
\label{tab:dx_per_task}
\begin{tabular*}{\columnwidth}{@{\extracolsep{\fill}}lrr@{}}\toprule
Task & TopoDex & +Human\\\midrule
Box cleanup & 88.00 & 100.00\\
Can sort & 100.00 & 98.00\\
Coffee & 62.00 & 58.00\\
Drawer cleanup & 76.00 & 82.00\\
Lift tray & 30.00 & 38.00\\
Pouring & 78.00 & 70.00\\
\midrule
Overall & 72.33 & 74.33\\
\bottomrule\end{tabular*}

\end{table}

At evaluation, each Adapter is paired with the frozen robot-only 50K GR00T Desired predictor and receives predicted Desired plus the executing policy's state and command histories. Held-out tasks use seeds 0--49, H50/E50, and a 720-step limit. Table~\ref{tab:robocasa_adapter_transfer} compares reuse with the model jointly trained on all 24 tasks, evaluated on the same held-out subsets. On the 12- and 18-task subsets, reuse achieves 65.00\% (390/600) and 63.33\% (570/900), compared with 66.83\% (401/600) and 66.00\% (594/900) for joint training. These small gaps support reuse beyond the Adapter's training tasks.
\begin{table}[!tbp]
\centering

\begingroup
\captionsetup{hypcap=false,position=top}
\caption{{\textbf{RoboCasa Adapter reuse: SR (\%).} The Desired predictor is trained on all 24 tasks and frozen. Joint training is evaluated on the same test tasks as Adapter reuse.}}
\label{tab:robocasa_adapter_transfer}
\small
\begin{tabular*}{\columnwidth}{@{\extracolsep{\fill}}lrr@{}}
\toprule
\textbf{Adapter data $\rightarrow$ test} & \textbf{Joint training} & \textbf{Reuse}\\
\midrule
12 tasks $\rightarrow$ 12 held-out & 66.83 & 65.00\\
6 tasks $\rightarrow$ 18 held-out & 66.00 & 63.33\\
\bottomrule
\end{tabular*}
\endgroup

\end{table}

\subsection{Cross-embodiment task reuse}
\label{app:cross_embodiment_transfer}
\revPurpose{We test whether learned motion generation can be reused across hands by pairing a frozen source Desired predictor with a target-hand Command Adapter. The shared geometric interface allows the predictor to specify motion without directly producing the target hand's native commands.}

\begin{table}[!tbp]
\centering

\begingroup

\captionsetup{hypcap=false,position=top}
\caption{{\textbf{Fourier-to-Inspire task reuse.} Desired generation is frozen. Seen/unseen refers to target Adapter training; all planned trials are counted.}}
\label{tab:fourier_inspire_transfer}
\small
\begin{tabular*}{\columnwidth}{@{\extracolsep{\fill}}lrrr@{}}
\toprule
Evaluation tasks & Tasks & Successes / trials & SR (\%)\\
\midrule
Adapter-seen & 12 & 351 / 600 & 58.50\\
\textbf{Adapter-unseen} & 12 & \revData{261} / 600 & \textbf{\revData{43.50}}\\
All & 24 & \revData{612} / 1,200 & \revData{51.00}\\
\bottomrule
\end{tabular*}
\endgroup

\end{table}
\begin{table*}[!b]
\begingroup
\centering
\caption{{\textbf{Complete grouped ablations.} Full21, Tip, Vel., and Acc. measure Desired full-hand position, fingertip position, full-hand velocity, and full-hand acceleration errors before adaptation. SR measures closed-loop task completion.}}
\label{tab:ablation_complete}
\label{tab:ablation_supplementary}
\label{tab:ablation_offline}
\small
\begin{tabular*}{\textwidth}{@{\extracolsep{\fill}}lrrrrr@{}}
\toprule
\textbf{Variant} & \textbf{SR (\%)}$\uparrow$ & \shortstack{\textbf{Full21}\\(mm)$\downarrow$} & \shortstack{\textbf{Tip}\\(mm)$\downarrow$} & \shortstack{\textbf{Vel.}\\(m/s)$\downarrow$} & \shortstack{\textbf{Acc.}\\(m/s$^2$)$\downarrow$}\\
\midrule
\rowcolor{topoblue!7}
\multicolumn{6}{@{}l}{\textbf{A. Observation structure}}\\
w/o Tree message passing & 65.17 & 45.372 & 49.180 & 0.142 & 3.799\\
Rewired observation tree & 65.92 & 44.840 & 49.009 & 0.141 & 3.769\\
w/o Topology history & 64.83 & 48.130 & 52.322 & 0.143 & 3.822\\
\midrule
\rowcolor{topopurple!7}
\multicolumn{6}{@{}l}{\textbf{B. Generation structure}}\\
w/o Inter-finger interaction & 65.83 & 44.979 & 48.317 & 0.142 & 3.801\\
Cartesian Desired & 66.08 & \textbf{43.615} & \textbf{47.172} & 0.141 & 3.837\\
w/o palm conditioning & 65.00 & 45.992 & 49.215 & 0.138 & 3.644\\
\midrule
\rowcolor{topogreen!9}
\multicolumn{6}{@{}l}{\textbf{C. Native execution}}\\
Adapter replaced by IK & 60.92 & --- & --- & --- & ---\\
\midrule
\textbf{Full} & \textbf{68.08} & 43.721 & 47.932 & \textbf{0.125} & \textbf{3.126}\\
\bottomrule
\end{tabular*}
\endgroup
\end{table*}

\paragraph{Fourier to Inspire.}
We keep the GR-1 body, arms, and RoboCasa tasks, replacing Fourier hands with Inspire hands. The source model, trained on all 24 Fourier tasks, remains frozen at 50K. It receives current Inspire observations, reconstructs predicted palm motion and articulation using Inspire morphology, and passes Desired to the target Adapter.

The Adapter is trained on 12 of the 24 tasks. Official GR-1 teleoperated demonstrations are retargeted to Inspire and executed in RoboCasa; episodes meeting its task-success criterion form 6,000 target-execution trajectories, with 5\% held out. This is half the original 12-task collection and one quarter of the full collection. The randomly initialized Adapter trains for 30K updates on source-predicted Desired and the issued target commands. \revPurpose{Seen/unseen refers to Adapter coverage.}

Evaluation freezes all parameters and uses 50 trials per task (seeds 0--49), 20\,Hz, H50/E50, and 720 control steps. Table~\ref{tab:fourier_inspire_transfer} reports 58.50\% on seen and 43.50\% on unseen tasks. The 15.00~pp gap indicates that task coverage still affects command adaptation, although the mapping supports execution beyond its training tasks.

\paragraph{BrainCo to Dex3.}
The BrainCo predictor and existing Dex3 Adapter are frozen at their respective 30K checkpoints. The predictor receives current Dex3 observations, reconstructs predicted palm motion and articulation using Dex3 morphology, and passes Desired to the target Adapter.

The five held-out configurations are left-hand front-to-tray placement, left-hand selection of the right-side target into a tray, low left-to-right handover, left-hand pumpkin placement onto a shelf, and bimanual box placement onto a support. They have no Dex3 demonstrations and were excluded from Adapter training. With 20 trials per category, Table~\ref{tab:adapter_transfer} reports 54/100 successes. \revClarity{The Inspire and Dex3 results show that a shared topological geometry interface enables learned motion generation to be reused across hand morphologies through target-specific control adapters. This separation of motion generation from embodiment-specific control provides a foundation for policies that share dexterous manipulation capabilities across embodiments.}

\begin{figure*}[!tbp]
\centering
\includegraphics[width=\textwidth]{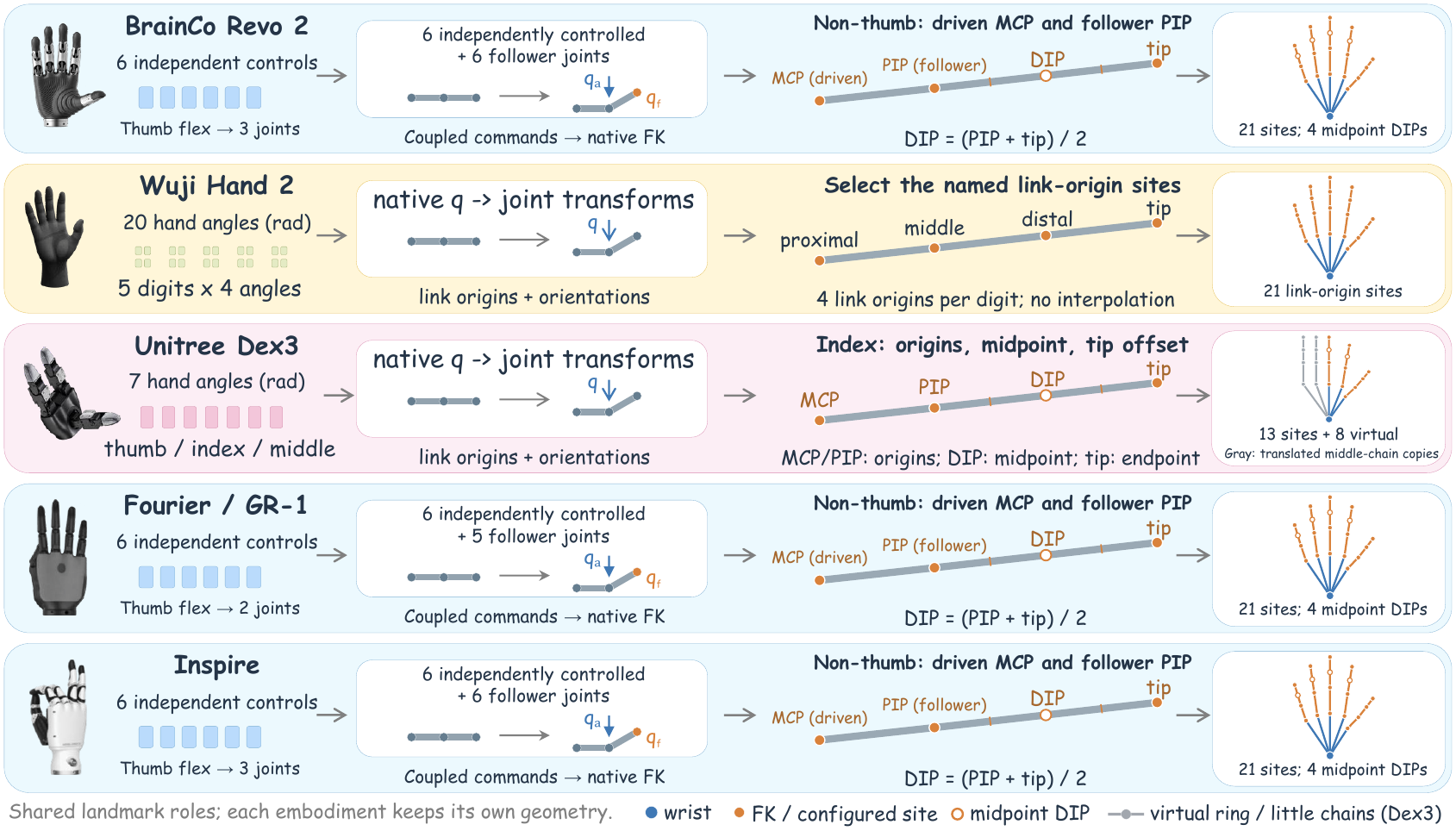}
\captionsetup{hypcap=false}\caption{\textbf{Native-state construction of TopoHand-21.} Native hand kinematics and embodiment-specific landmark sampling construct the shared interface. Filled orange points denote FK/configured sites, hollow orange points denote midpoint DIPs, and gray chains denote Dex3's virtual ring and little fingers.}
\label{fig:native_hand_mapping}
\end{figure*}

\section{Structural and execution ablations}
\label{app:experiments}
\revPurpose{Table~\ref{tab:ablation_complete} separates three questions: whether anatomical observation structure provides useful context, whether structured motion generation improves predicted trajectories, and whether the learned Adapter improves native execution.} All variants use the same split, pretrained VLM, and 50K training budget without human-motion pretraining. SR aggregates 1,200 trials.

\paragraph{Structural controls.}
Jointwise MLPs replace tree attention while retaining node geometry, identities, and ordered pooling. Rewiring changes internal encoder edges but preserves wrist-to-base connections, degree, depth, and reconstruction geometry. Removing topology history repeats current geometry in Desired's history path while retaining native state and command histories.

\revClarity{To remove inter-finger interaction, we zero the output of the within-hand finger-attention module, preventing information exchange through this module while retaining the remaining generation structure.} Removing palm conditioning zeroes projected features and bias during training and inference, retaining parameters, current geometry, global prediction, and FK placement. \revClarity{Cartesian Desired directly predicts the XYZ coordinates of the 20 non-wrist landmarks per hand in the palm frame, replacing angle prediction followed by bone-chain FK. Palm pose still transforms these landmarks into the reference frame, while finger-wise flow generation and the Command Adapter are retained.}

\paragraph{Execution control.}
\revPurpose{To test the learned command mapping, we replace the Adapter with an IK-based executor while retaining Full's Desired predictor, initial scenes, sampling, and H50/E50. Subsequent observations follow each executor's actions.} Arm IK uses measured/preceding solutions, URDF limits, a $12^\circ$ joint-step bound, and acceptance thresholds of 2\,cm and $10^\circ$; rejection holds position. Hand fitting optimizes six Fourier controls against 21 equally weighted landmarks through native FK.

\subsection{Trajectory metrics and interpretation}
\label{app:adapter_diagnostics}
Final 50K checkpoints predict 50-step chunks on 4,800 validation windows (24 tasks, 50 trajectories/task, four windows/trajectory), at 20\,Hz with four flow steps. Command-derived targets and pre-Adapter predictions use the current camera frame without alignment. Full21/Tip average Euclidean errors over 42 landmarks/ten tips. Velocity/acceleration errors average norms of first/second difference errors with $\Delta t=0.05$\,s over valid points, times, and windows; differences stay within each window.

\revClarity{Cartesian Desired has slightly lower pointwise position errors, but Full achieves lower velocity and acceleration errors and raises SR from 66.08\% to 68.08\%. This indicates that the benefits of topology-structured generation extend beyond pointwise spatial fit to fidelity to demonstrated motion changes and closed-loop task completion. Removing tree message passing, motion history, inter-finger interaction, or palm conditioning reduces SR, supporting complementary roles for structured observations, temporal context, and palm--finger coordination.}

\section{Representation reconstruction fidelity}
\label{app:qualitative}\label{app:reconstruction_fidelity}
We measure how closely Palm18 and Kine42 preserve demonstrated hand geometry through an encoding--reconstruction round trip.

\paragraph{Construction and reconstruction.}
For each held-out window, native FK and the platform-specific mappings in Appendix~\ref{app:robot} convert the demonstrated commands into target TopoHand-21 trajectories. We extract Palm18 wrist positions and orientations and derive Kine42 angular displacements from these target landmarks relative to the current hand configuration. The bone-chain FK in Figure~\ref{fig:supp_fk} then reconstructs the landmarks from these target encodings, keeping the observed base anchors, bone lengths, and scale fixed throughout the window. This evaluates the representation itself, independently of learned motion prediction and command execution.

\paragraph{Evaluation.}
Table~\ref{tab:representation_roundtrip} gives the validation-window count for each hand and data source; each window contains 50 future frames. We compare reconstructed and native-FK target landmarks in the same reference frame, without rigid or scale alignment. Full21 MPJPE is the mean Euclidean point error over all 21 landmarks, future frames, hands, and windows, reported in millimeters. The resulting 0.667--1.676\,mm errors quantify the geometric discrepancy introduced by this encoding and fixed-morphology reconstruction.

\begin{table}[!tbp]
\centering

\centering
\caption{\textbf{Target-encoding reconstruction fidelity.} Unaligned Full21 MPJPE by hand and data source.}
\label{tab:representation_roundtrip}
\small

\begin{tabular*}{\columnwidth}{@{\extracolsep{\fill}}lrr@{}}
\toprule
\textbf{Hand / data source} & \textbf{Windows} & \textbf{Full21 (mm)} $\downarrow$ \\
\midrule
Wuji / {real-world} & 203 & 1.542 \\
BrainCo / {real-world} & 128 & 1.208 \\
Dex3 / {real-world} & 112 & 1.034 \\
Fourier / DexMimicGen & 608 & 0.667 \\
Inspire / DexMimicGen & 616 & 1.676 \\
\midrule
Fourier / RoboCasa & 4,800 & 0.708 \\
\bottomrule
\end{tabular*}

\end{table}

\section{Hand mappings and real-world tasks}
\label{app:robot}
\begin{table}[!tbp]
\centering

\centering\caption{\textbf{Five {real-world} task categories and success criteria.}}
\label{tab:physical_task_catalog}
\footnotesize
\begin{tabular}{@{}p{0.25\columnwidth}p{0.70\columnwidth}@{}}
\toprule
\textbf{Category} & \textbf{Required completion}\\\midrule
Pick-and-place & The designated hand transports the object to the target and completes placement.\\
Object selection & Select the specified object among distractors and complete its instructed manipulation.\\
Inter-hand transfer & The recipient holds the object after donor release and completes subsequent placement if required.\\
Precision manipulation & Achieve the instructed shelf placement, ring--post alignment, insertion, or stacking relation.\\
Bimanual coordination & Both hands complete their assigned roles and the full manipulation sequence.\\
\bottomrule\end{tabular}
\end{table}
\subsection{Constructing TopoHand-21 from native states}
\label{app:native_hand_mapping}
\revPurpose{Figure~\ref{fig:native_hand_mapping} shows how different native hand mechanisms are mapped to the same wrist and finger-node roles, providing a consistent geometric interface for motion prediction and adaptation. Native FK respects each hand's joint coupling, while the mappings below specify physical, interpolated, and virtual sites.} A point attached to link $\ell_j$ is $\mathbf p_j=\mathbf t_{\ell_j}+\mathbf R_{\ell_j}\mathbf o_j$, where $\mathbf o_j$ is its fixed local offset. Arm pose and mounting transforms place the hand in the reference frame.

\paragraph{BrainCo and Wuji.}
BrainCo uses six independently controlled joints and six coupled follower joints. Before FK, follower angles are obtained from the URDF relation $q_f=a q_a+b$. Non-thumb MCP/PIP sites are proximal/intermediate link origins; DIP is a rigid PIP--tip midpoint. Together with the wrist and thumb, these give 17 origins and four midpoint sites. Wuji directly uses 20 angles and selects the wrist plus four named link origins per digit.

\paragraph{Dex3.}
Seven native angles control three physical fingers. Thumb sites follow its chain; index/middle DIPs are PIP--tip midpoints and fingertips use fixed local offsets. Fixed translations of the middle chain supply eight virtual ring/little sites. \revConfig{The resulting 13 physical-chain and eight virtual sites are all included in Desired and the reconstruction evaluation in Appendix~\ref{app:reconstruction_fidelity}.}

\paragraph{Fourier and Inspire.}
Both use six independently controlled joints, with five coupled follower joints for Fourier and six for Inspire. Follower commands are determined by the independent controls before FK. Each non-thumb flexion control is shared by two joints; thumb flexion controls two joints in Fourier and three in Inspire, with a separate thumb-rotation control. The expansion follows the simulator's control mapping and native joint limits. Non-thumb MCP/PIP use proximal/intermediate origins for Fourier and proximal/distal origins for Inspire. Tips are fixed distal-link sites and DIPs are PIP--tip midpoints. Three thumb origins, a thumb tip, and the wrist complete 21 landmarks. RoboCasa places the hand through body/arm joint FK; DexMimicGen uses the commanded absolute end-effector pose and hand-mount transform. Thus command-derived targets combine hand FK with the environment's pose convention.

\subsection{Task coverage and evaluation}
Figures~\ref{fig:supp_physical_tasks}--\ref{fig:supp_wuji_tasks} show the three catalogs, and Table~\ref{tab:physical_task_catalog} defines their shared categories. BrainCo, Dex3, and Wuji contain 23, nine, and five subtasks, with category counts $(8,4,4,4,3)$, $(4,1,2,1,1)$, and $(1,1,1,1,1)$. Each subtask uses 50 teleoperated demonstrations, giving 1,150, 450, and 250 per platform. Twenty trials per subtask give 460, 180, and 100 trials per model. Methods match instructions, objects, initializations, budgets, and category assignments within each platform.

\subsection{Success and category-macro SR}
Success requires autonomous completion of the full instruction within budget, including required post-transfer placement. Timeouts or assisted completion fail. For platform $e$ and category $k$,
\begin{equation}
\begin{aligned}
\mathrm{SR}_{e,k} &= \frac{1}{|\mathcal I_{e,k}|}
\sum_{i\in\mathcal I_{e,k}}r_{e,i},\\
\mathrm{MacroSR}_e &= \frac15\sum_{k=1}^{5}\mathrm{SR}_{e,k}.
\end{aligned}
\label{eq:physical_macro_sr}
\end{equation}
$\mathcal I_{e,k}$ is the subtask set and $r_{e,i}$ its success percentage. Equal category weights prevent categories with more variants from dominating. Cross-platform summaries equally average platform macro SRs; gains are computed before rounding. StarVLA and both TopoDex training variants use GR00T with matched robot data and evaluation conditions.

\clearpage
\begingroup
\newcommand{\taskcatalogwidth}{.855\textwidth}
\makeatletter
\setlength{\@dblfptop}{0pt}
\setlength{\@dblfpbot}{0pt plus 1fil}
\makeatother

\begin{figure*}[p]
\centering
\includegraphics[width=\taskcatalogwidth]{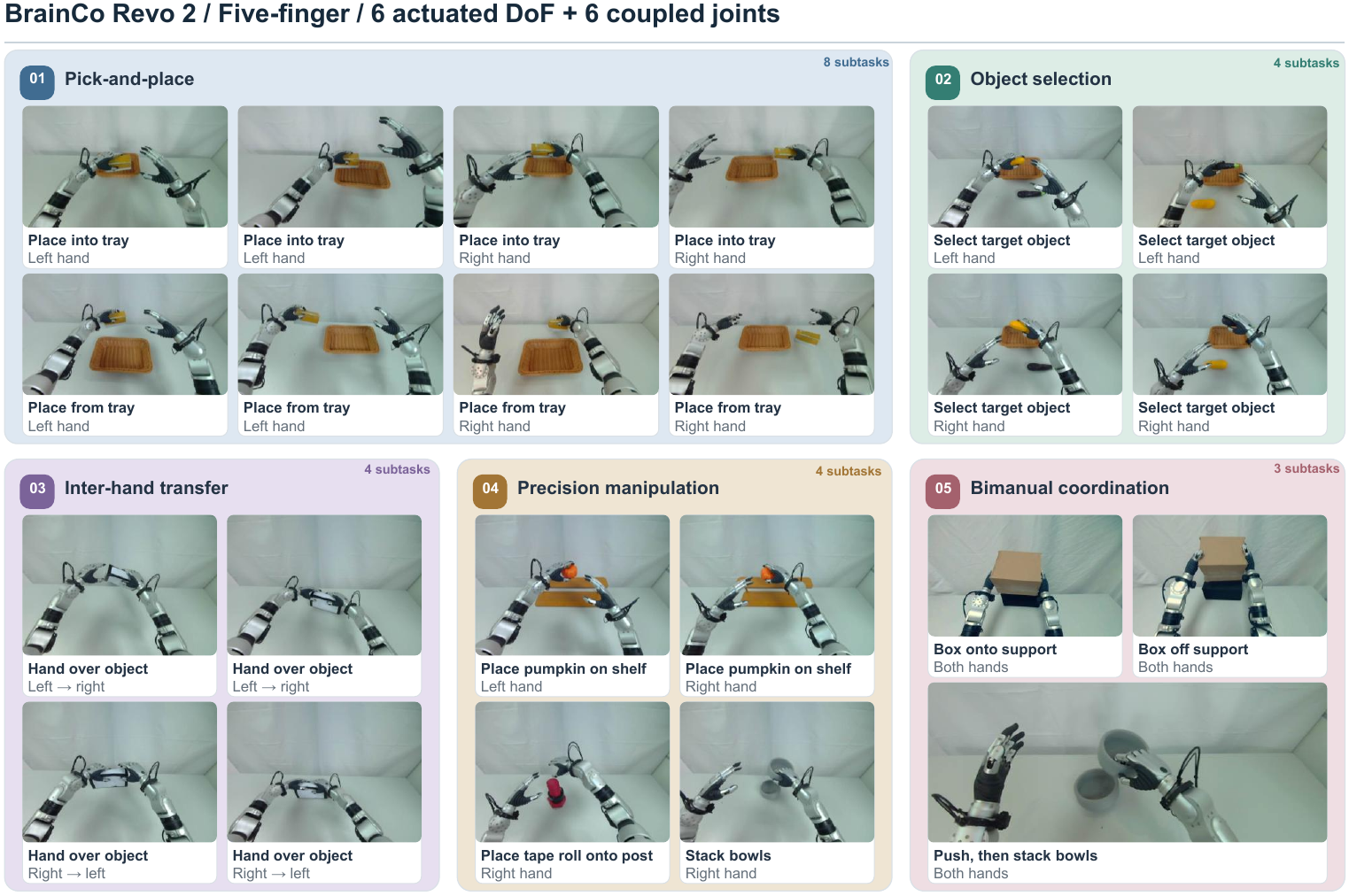}
\caption{\textbf{BrainCo task catalog.} The 23 subtasks cover five shared categories. Labels specify objects, goals, and hand roles.}
\label{fig:supp_physical_tasks}
\par\vspace{4pt}
\includegraphics[width=\taskcatalogwidth]{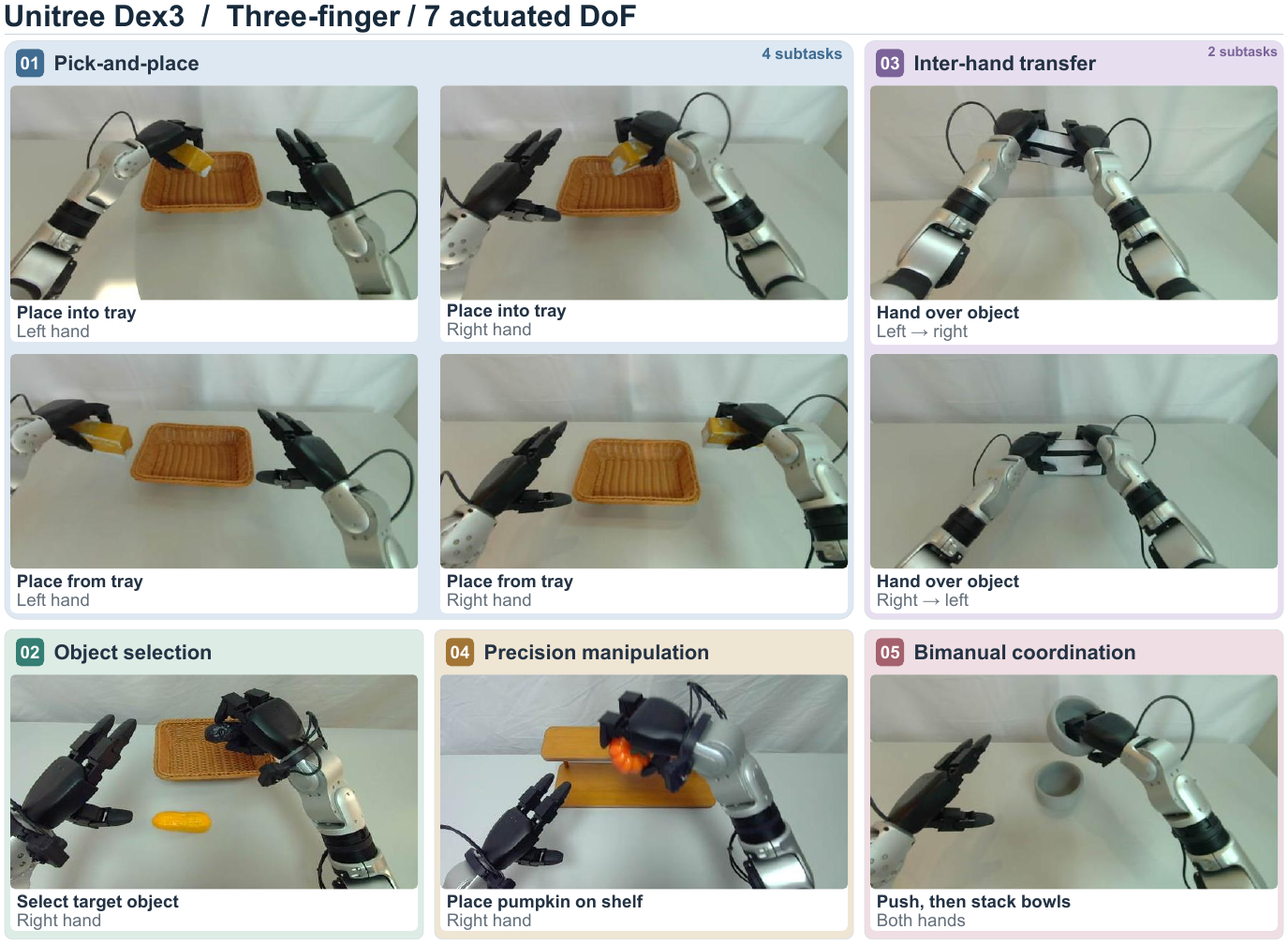}
\caption{\textbf{Dex3 task catalog.} Nine subtasks cover the five shared categories. Labels specify task goals and hand roles.}
\label{fig:supp_dex3_tasks}
\end{figure*}

\clearpage
\twocolumn[{%
\begin{minipage}{\textwidth}
\centering
\includegraphics[width=\taskcatalogwidth]{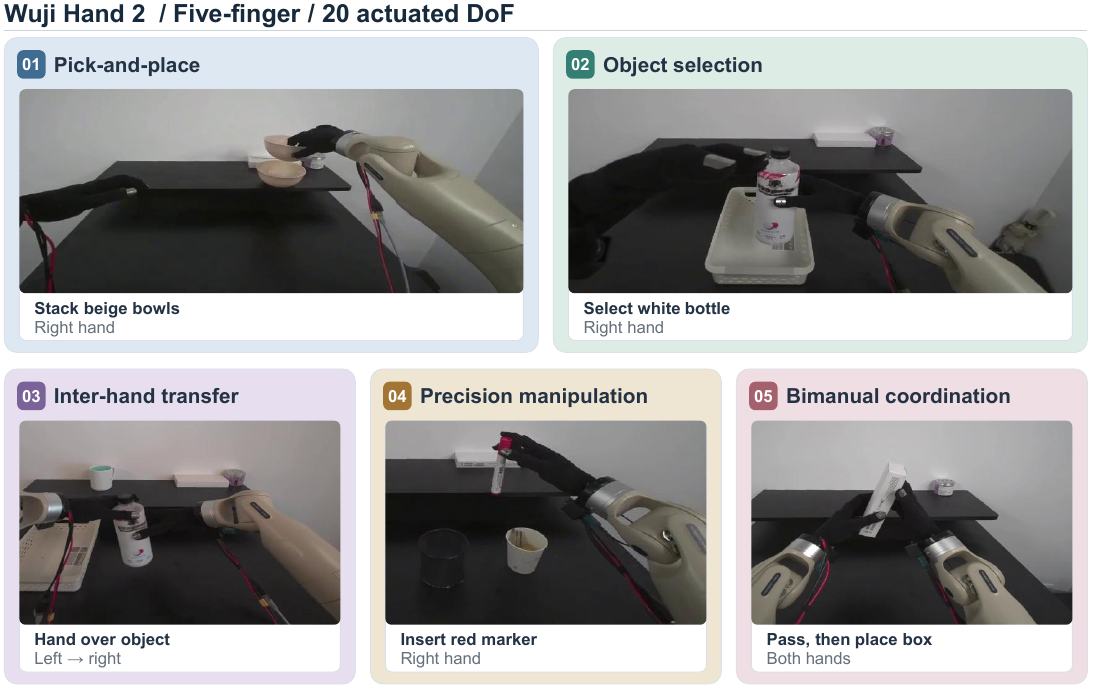}
\captionsetup{hypcap=false}
\captionof{figure}{\textbf{Wuji Hand~2 task catalog.} Five subtasks cover the five shared categories. Labels specify task goals and hand roles.}
\label{fig:supp_wuji_tasks}
\end{minipage}
}]

\endgroup

\section{Hand-shape prediction and task success on DexJoCo}
\label{app:dexjoco_handshape}
\paragraph{Evaluation on an additional hand morphology.}
We additionally train and evaluate both methods on DexJoCo~\citep{DBLP:journals/corr/abs-2605-16257}, which uses four-finger, 16-DoF Allegro hands and adds a hand morphology beyond the five studied in the main experiments. Its single- and bimanual tasks involve finger placement, object enclosure, and tool manipulation. This setting lets us assess whether TopoDex's hand-shape advantages extend to another morphology by measuring joint-space accuracy, wrist-local geometry, and temporal changes alongside closed-loop task success.

\subsection{Hand-shape prediction accuracy}
\paragraph{Training and evaluation protocol.}
Following the default setup in the main paper, StarVLA uses a Qwen vision--language backbone and a GR00T flow-matching action head. TopoDex builds on this configuration with topology-structured finger generation and an embodiment-specific Command Adapter. For Allegro, the shared geometric interface contains one wrist and four four-point finger chains; the unused fifth chain is padded and masked. Both methods use the same DexJoCo Rand Obj split: 95 training demonstrations and five held-out validation demonstrations per task across 11 tasks (1,045 training and 55 validation demonstrations). We train for 50K updates with an eight-step observation history and 50-step prediction/execution chunks (H50/E50) at 30\,Hz. Hand-shape errors are measured against demonstration ground truth on all 25,876 valid, overlapping H50 windows from the validation split, separately from closed-loop task success. Errors are averaged within each window and task, then equally across tasks.

Predicted and ground-truth commands pass through the effective native-command mapping; only active hands are evaluated. Joint-angle MAE covers 16 finger joints per active hand. For local FK, wrist translation and rotation are set to zero for both commands. Whole-hand MPJPE averages Euclidean error over 16 non-root finger landmarks; fingertip FK averages the index, middle, ring, and thumb tips. Fingertip PCK@5\,mm is the percentage of fingertip predictions within 5\,mm of their ground truth. Tip-pair MAE averages the absolute error in all six pairwise distances among the four fingertips, relative to the demonstrated distances. The $\Delta q$ MAE compares successive joint-angle increments over the 49 transitions within each window. At the 30\,Hz command rate, velocity MAE is $30\Delta q$ MAE and expresses the same temporal error per second.

\begin{table}[!tbp]\centering\small
\caption{\textbf{Full-window hand-shape prediction on DexJoCo.} Both models use the same 25,876 held-out H50 windows and task-equal averaging. Arrows indicate the preferred direction. Gain is relative error reduction (\%) or absolute PCK increase (pp), computed from unrounded means.}
\label{tab:dexjoco_handshape_main}
\begin{tabular*}{\columnwidth}{@{\extracolsep{\fill}}lrrr@{}}\toprule
Metric & StarVLA & TopoDex & Gain\\\midrule
Joint MAE ($^\circ$) $\downarrow$ & 5.936 & \textbf{5.338} & 10.1\%\\
Hand FK (mm) $\downarrow$ & 5.202 & \textbf{4.694} & 9.8\%\\
Tip FK (mm) $\downarrow$ & 14.281 & \textbf{12.912} & 9.6\%\\
Tip PCK@5 mm (\%) $\uparrow$ & 45.49 & \textbf{57.08} & +11.59 pp\\
Tip-pair MAE (mm) $\downarrow$ & 10.528 & \textbf{9.599} & 8.8\%\\
$\Delta q$ MAE ($^\circ$) $\downarrow$ & 0.751 & \textbf{0.581} & 22.6\%\\
Velocity ($^\circ$/s) $\downarrow$ & 22.541 & \textbf{17.439} & 22.6\%\\
\bottomrule\end{tabular*}\end{table}

\paragraph{Spatial hand-shape accuracy.}
Table~\ref{tab:dexjoco_handshape_main} shows a 10.1\% reduction in joint-angle MAE, from 5.936$^\circ$ to 5.338$^\circ$. Whole-hand local FK error falls by 9.8\%, from 5.202 to 4.694\,mm, and fingertip error falls by 9.6\%, from 14.281 to 12.912\,mm. The agreement across joint and Cartesian measurements indicates closer finger articulation and local finger placement. Because wrist pose is removed in the FK comparison, this geometric improvement is attributable to the predicted hand configuration rather than a change in global wrist position. The fingertip result further shows that the improvement reaches the manipulation endpoints.

\paragraph{Fingertip precision and relative geometry.}
Fingertip PCK@5\,mm rises from 45.49\% to 57.08\%, an increase of 11.59 percentage points. Together with lower mean fingertip error, this shows that more predicted fingertips fall within a tight spatial tolerance of the demonstration. Tip-pair MAE decreases from 10.528 to 9.599\,mm, an 8.8\% reduction. Pairwise distances describe the hand's relative fingertip layout and are invariant to a common rigid translation or rotation. Their lower error therefore supports more accurate opening and enclosure geometry, complementing the wrist-local position errors. Together, the two metrics connect precise fingertip placement with coordinated finger spacing, consistent with TopoDex's topology-structured generation.

\paragraph{Following hand-shape changes.}
The $\Delta q$ error falls from 0.751$^\circ$ to 0.581$^\circ$, a 22.6\% reduction. It measures deviation from demonstrated increments, so the benefit concerns the evolution of articulation through the prediction window. Together, these results support more accurate local finger configurations and closer tracking of demonstrated hand-shape changes.

\subsection{Closed-loop task completion}
\paragraph{Protocol and uncertainty.}
Both 50K models are evaluated on all 11 tasks for three rounds of 50 episodes per task, with matching environment seeds and initial states across models. Each model therefore completes 150 trials per task and 1,650 trials overall. Table~\ref{tab:dexjoco_success} reports the mean and sample standard deviation of the three round-level success rates. Since all tasks have the same number of trials, task-equal and pooled overall success rates coincide.

\begin{table}[!tbp]\centering\footnotesize
\caption{\textbf{Three-round closed-loop success on DexJoCo.} Each round has 50 episodes per task, totaling 1,650 episodes per model. Values are mean $\pm$ sample SD over three rounds (\%); gains are TopoDex minus StarVLA in percentage points.}
\label{tab:dexjoco_success}
\begin{tabular*}{\columnwidth}{@{\extracolsep{\fill}}lrrr@{}}\toprule
Task & StarVLA & TopoDex & Gain\\\midrule
Assembly & $8.00 \pm 3.46$ & $10.00 \pm 2.00$ & $+2.00$\\
Hanoi & $25.33 \pm 2.31$ & $42.00 \pm 3.46$ & $+16.67$\\
Microwave cook & $70.67 \pm 7.57$ & $65.33 \pm 2.31$ & $-5.33$\\
Photograph & $8.67 \pm 2.31$ & $11.33 \pm 1.15$ & $+2.67$\\
Unlock iPad & $0.67 \pm 1.15$ & $22.00 \pm 3.46$ & $+21.33$\\
Click mouse & $64.67 \pm 2.31$ & $88.00 \pm 4.00$ & $+23.33$\\
Fold glasses & $46.00 \pm 0.00$ & $60.67 \pm 4.16$ & $+14.67$\\
Hammer nail & $63.33 \pm 6.11$ & $53.33 \pm 1.15$ & $-10.00$\\
Pick bucket & $58.00 \pm 2.00$ & $79.33 \pm 3.06$ & $+21.33$\\
Pinch tongs & $62.00 \pm 7.21$ & $59.33 \pm 5.03$ & $-2.67$\\
Water plant & $54.00 \pm 8.00$ & $88.67 \pm 2.31$ & $+34.67$\\
\midrule
Task-equal overall & $41.94\pm1.15$ & $\mathbf{52.73\pm0.96}$ & $+10.79$\\
\bottomrule\end{tabular*}\end{table}

\paragraph{Task success.}
TopoDex succeeds in 870/1,650 episodes (52.73\%) and StarVLA in 692/1,650 (41.94\%), a gain of 10.79 percentage points. Their pooled Wilson 95\% intervals are [50.31, 55.13]\% and [39.58, 44.34]\%, respectively; these describe each pooled success proportion, while the table's standard deviations describe variation across rounds. TopoDex has higher mean success on eight of eleven tasks. The largest gains occur in watering (+34.67 points), mouse clicking (+23.33), and iPad unlocking and bucket lifting (each +21.33). It is lower on microwave cooking ($-5.33$), hammering ($-10.00$), and tongs ($-2.67$).

The combined evidence supports a hand-shape advantage of the complete TopoDex model: its predictions are closer to the demonstrated local geometry and temporal changes, and its average closed-loop completion rate is higher. Figure~\ref{fig:grasp_dexjoco} illustrates how finger placement and maintained closure differ during execution.

\section{Grasp formation and tracking in simulation}\label{app:grasp_simulation}
\subsection{Qualitative grasp comparisons}\label{app:grasp_comparisons}
\paragraph{Grasp shape during lifting and transport.}
Both methods put the croissant in the pan in Figure~\ref{fig:grasp_rc}(a). StarVLA initially holds it near one end, whereas TopoDex curls several fingers around it. Both methods grasp and lift the pear in (b). TopoDex wraps its fingers farther around the fruit, so its grasp appears more secure during the lift. TopoDex holds the croissant as the wrist turns toward the plate (c) or pot (d). The tomato stays in the curled fingers as it moves from the tray toward the basket (e).
\par
\paragraph{Grasp changes with the task.}
In Figure~\ref{fig:grasp_dx}(a), TopoDex holds the can as it crosses the drawer rim. During handover (b), the receiving fingers close around the can and guide it into the blue bin. StarVLA loses the can before placement in both examples. In the capsule task (c), TopoDex seats the capsule in its holder. Pouring (d) instead requires keeping hold of the cup as the wrist turns. For the tray (e), the fingers reach around the blue handle to lift it. Across these examples, the relevant difference is where the fingers close and how long they maintain contact as the wrist moves.
\par

\paragraph{DexJoCo: finger placement and maintained closure.}
Figure~\ref{fig:grasp_dexjoco} compares five tasks at matched video times. In Hanoi (a), StarVLA's red block is outside the fingers at 19.83\,s, while TopoDex has placed it and is transferring the yellow block. Mouse clicking (b) exposes different finger orientations relative to the mouse surface. Folding glasses (c) shows how the fingers close around the thin frame as its orientation changes. Bucket loading and lifting (d) require a transition from holding the small package to holding the basket handle. In the tongs example (e), StarVLA's tongs have left the grasp in later frames, whereas TopoDex retains and closes the handles. These views illustrate the spatial placement and evolving closure that motivate the local FK and joint-increment measurements in Appendix~\ref{app:dexjoco_handshape}.
\par

\subsection{Closed-loop hand geometry tracking}\label{app:grasp_tracking}
To assess how closely each policy's output hand motion is realized during execution, we compare its output geometry with its own measured hand geometry at matched time steps across all 24 RoboCasa test tasks. For each hand, we compute the absolute difference between output and measured fingertip distances, averaging over all ten pairs and separately over the four pairs involving the thumb. For palm-frame error, we express each hand shape in its own palm frame and average the Euclidean distances between corresponding fingertips.
\par\medskip\noindent\begin{minipage}{\columnwidth}
\captionsetup{hypcap=false}
\captionof{table}{\textbf{Closed-loop tracking errors on 24 RoboCasa tasks.} Lower is better. All values are in millimeters.}\label{tab:hand_tracking}
\centering\small
\begin{tabular*}{\linewidth}{@{\extracolsep{\fill}}lrrr@{}}
\toprule
Output geometry & \shortstack{All 10\\pairs} & \shortstack{4 thumb\\pairs} & \shortstack{Palm-frame\\fingertips}\\
\midrule
StarVLA: native FK & 10.57 & 24.49 & 15.44\\
TopoDex: Desired & 7.14 & 12.23 & 13.60\\
TopoDex: Adapter + FK & \textbf{5.87} & \textbf{10.55} & \textbf{12.47}\\
\bottomrule\end{tabular*}
\end{minipage}\par\medskip
Table~\ref{tab:hand_tracking} shows lower mean errors for TopoDex's final native commands than for StarVLA on all three metrics. The largest relative reduction is for thumb-related pairs (24.49 to 10.55\,mm, or 56.9\%). Palm-frame fingertip error also falls from 15.44 to 12.47\,mm. Within TopoDex, applying native FK to the Command Adapter output yields geometry closer to the measured hand than Desired on all three metrics. Across the 24 tasks, TopoDex thus tracks its commanded hand shape more closely on average, especially the spacing between the thumb and the other fingertips.\par

\clearpage
\onecolumn
\newcommand{\graspplate}[4]{%
  \noindent\begin{minipage}{\textwidth}
  \hbox{\includegraphics[width=\textwidth]{figures/grasp_active_#1.pdf}}
  \captionsetup{hypcap=false,skip=4pt}
  \captionof{figure}{\textbf{#2} #3}\label{#4}
  \end{minipage}\par}
\graspplate{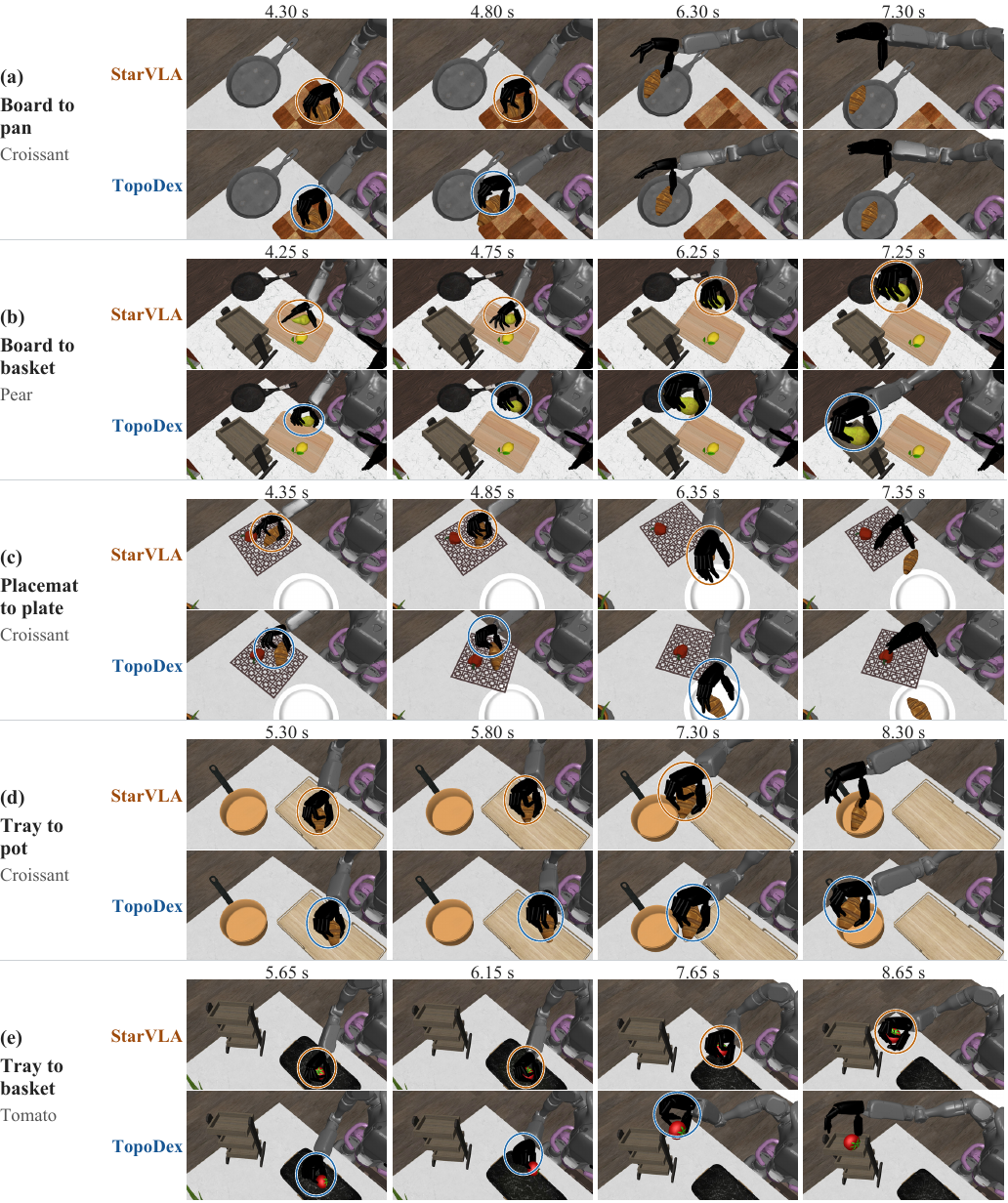}{Grasp configurations in five RoboCasa tasks.}{Columns show matched times for StarVLA and TopoDex. Outlines mark hands manipulating the target object.}{fig:grasp_rc}
\clearpage
\graspplate{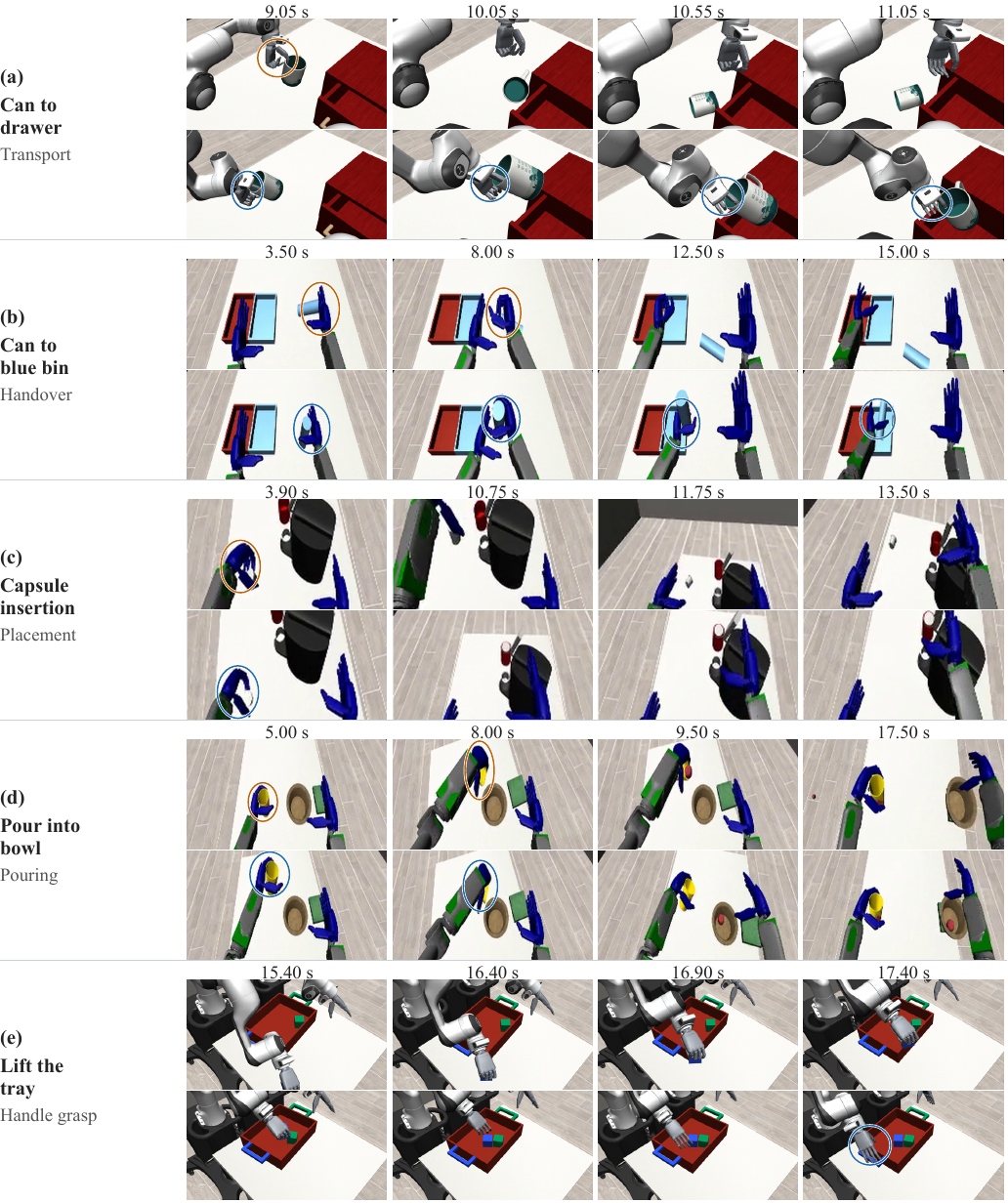}{Grasp configurations in five DexMimicGen tasks.}{Matched frames show transport, handover, insertion, pouring, and tray lifting. Outlines mark hands manipulating the target object.}{fig:grasp_dx}

\clearpage\noindent\begin{minipage}{\textwidth}\centering
\includegraphics[width=\textwidth]{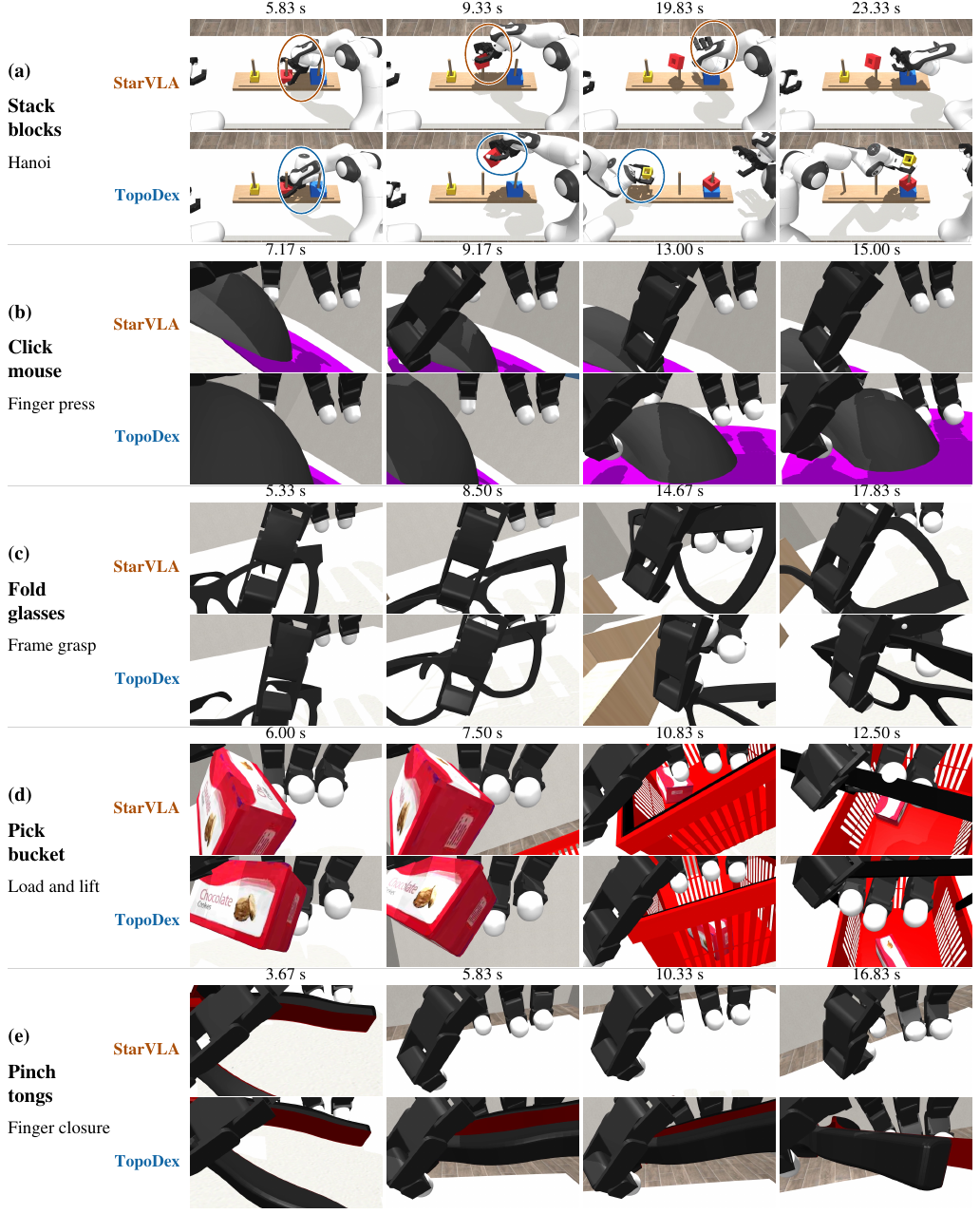}
\captionsetup{hypcap=false,skip=4pt}\captionof{figure}{\textbf{Hand configurations in five DexJoCo tasks.} Both models use 50K checkpoints and matched initial conditions. Columns show the same elapsed video times, camera, and crop for each pair. Outlines mark hands in the overview.}\label{fig:grasp_dexjoco}
\end{minipage}\par
\twocolumn

\ifdefined\TopoDexSupplementOnly
  \input{sections/appendix_references}
\fi

\else
  \ifdefined\TopoDexCombined
    \clearpage
    
  \fi
\fi
\end{document}